\documentclass[letterpaper,10pt,conference]{ieeeconf}

\IEEEoverridecommandlockouts
\usepackage{graphicx}
\usepackage{booktabs}
\usepackage{multirow}
\usepackage{amsmath}
\usepackage{amssymb}
\usepackage{microtype}
\usepackage[table]{xcolor}
\definecolor{tintc}{HTML}{E9EFF6} %
\usepackage{url}
\usepackage[hidelinks]{hyperref}
\graphicspath{{figures/}}
\newcommand{\NUDGEPlus}{NUDGE\textsuperscript{+}}
\newcommand{\BasePolicy}{\pi}
\newcommand{\ObsAt}[1]{o_{#1}}
\newcommand{\StateAt}[1]{s_{#1}}
\newcommand{\ChunkAt}[1]{A_{#1}}
\newcommand{\BaseActionAt}[1]{a_{#1}}

\newcommand{\BaseChunkAction}[2]{A_{#1}[#2]}
\newcommand{\AppliedActionAt}[1]{a'_{#1}}

\newcommand{\LocalProfileAt}[1]{D_{#1}}
\newcommand{\EfferenceAt}[1]{E_{#1}}
\newcommand{\VisualInputAt}[1]{V_{#1}}

\newcommand{\Deltaa}{\Delta a}
\newcommand{\ActionCorrectionAt}[1]{\Deltaa_{#1}}

\newcommand{\Transform}{T_\theta}
\newcommand{\ContextAt}[1]{z_{#1}} %
\newcommand{\PhaseAt}[1]{\tau_{#1}}

\newcommand{\NumTasks}{40} %
\newcommand{\EpsPerCell}{ten} %
\newcommand{\EpsPerMethod}{2,000} %
\newcommand{\LiberoHz}{20} %
\newcommand{\PredHorizon}{50} %
\newcommand{\ExecHorizon}{10} %
\newcommand{\TrainDelaySet}{\{0,4,8,12,16\}} %
\newcommand{\MaxTrainDelay}{16} %
\newcommand{\HeadParams}{0.56M} %
\newcommand{\ContextDim}{1658} %
\newcommand{\VisualDim}{1536} %
\newcommand{\VisualRes}{16} %
\newcommand{\HiddenWidth}{256} %
\newcommand{\Dropout}{0.05} %
\newcommand{\LossEnergy}{1} %
\newcommand{\LossRegA}{0.01} %
\newcommand{\LossRegB}{0.001} %
\newcommand{\GainScale}{0.7} %
\newcommand{\BiasScaleTrans}{0.25} %
\newcommand{\BiasScaleRot}{0.20} %
\newcommand{\BiasScaleGrip}{0.35} %
\newcommand{\AngleScale}{0.5} %
\newcommand{\AlohaDelay}{25} %
\newcommand{\AlohaTrials}{30} %
\newcommand{\ParamRatio}{38.5} %
\newcommand{\AlohaHz}{30} %
\newcommand{\BatchSize}{512} %
\newcommand{\LearnRate}{3\times10^{-4}} %
\newcommand{\WeightDecay}{10^{-5}} %
\newcommand{\LearnRateFloor}{10^{-6}} %
\newcommand{\ClipNorm}{1} %
\newcommand{\TrainSeed}{42} %
\newcommand{\PlannedEpochs}{160} %
\newcommand{\ValPercent}{10} %
\newcommand{\DriftThresh}{3.5} %
\newcommand{\DriftHeight}{1.5} %
\newcommand{\DriftPersist}{3} %
\newcommand{\DriftStart}{12} %
\newcommand{\DriftRefDelay}{4} %
\newcommand{\AtwocEpochs}{50} %
\newcommand{\AtwocBatch}{128} %
\newcommand{\AtwocLearnRate}{1\times10^{-4}} %
\newcommand{\RtcGuidance}{10} %
\newcommand{\DemoPairs}{2,885,660} %
\newcommand{\DemoEpisodes}{1,693} %
\newcommand{\DemoEpochsRun}{141} %
\newcommand{\DemoBestEpoch}{15} %
\newcommand{\RolloutSamples}{163,213} %
\newcommand{\RolloutEpisodes}{1,305} %
\newcommand{\AlohaExec}{25} %
\newcommand{\AlohaPairs}{36,077} %
\newcommand{\AlohaRollouts}{157} %
\newcommand{\AlohaRolloutsTrain}{141} %
\newcommand{\AlohaRolloutsVal}{16} %
\newcommand{\AlohaLogGain}{0.4} %
\newcommand{\AlohaBiasArm}{0.08} %
\newcommand{\AlohaBiasGrip}{0.12} %
\newcommand{\SplitTrain}{146,908} %
\newcommand{\SplitTrainEp}{1,175} %
\newcommand{\SplitVal}{16,305} %
\newcommand{\SplitValEp}{130} %
\newcommand{\DirectParams}{558,087} %
\newcommand{\FigDelaySec}{0.6} %
\newcommand{\FigArrowMag}{20} %
\newcommand{\FigArrowStride}{third} %
\newcommand{\UnseenDelays}{20,22,24} %
\newcommand{\UnseenEps}{300} %
\newcommand{\DevEpsPerDelay}{100} %
\newcommand{\DevEpsPooled}{200} %
\newcommand{\FigRampEnd}{3.20} %
\makeatletter
\newcommand{\TableScriptSizes}{%
  \expandafter\def\csname S@8\endcsname{\gdef\tf@size{8}\gdef\sf@size{7}\gdef\ssf@size{7}}%
  \expandafter\def\csname S@9\endcsname{\gdef\tf@size{9}\gdef\sf@size{7}\gdef\ssf@size{7}}}
\makeatother

\newcommand{\ResHighNaive}{77.0} %
\newcommand{\ResHighAtwoc}{80.25} %
\newcommand{\ResHighNudge}{80.63} %
\newcommand{\ResHighNudgeCorr}{0.031} %
\newcommand{\ResHighNudgePlus}{82.5} %
\newcommand{\ResHighNudgePlusJerk}{0.266} %
\newcommand{\ResHighNudgePlusCorr}{0.103} %
\newcommand{\ResHighNaiveInt}{77} %
\newcommand{\ResJerkCutAtwoc}{12.9} %
\newcommand{\ResJerkCutNaive}{17.1} %
\newcommand{\ResHighRtc}{84.75} %
\newcommand{\ResHighRtcJerk}{0.189} %
\newcommand{\ResUnseenNudge}{63.0} %
\newcommand{\ResUnseenNudgePlus}{74.7} %
\newcommand{\ResUnseenNaive}{63.3} %
\newcommand{\ResUnseenAtwoc}{64.0} %
\newcommand{\ResUnseenRtc}{69.7} %
\newcommand{\ResUnseenRtcJerk}{0.208} %
\newcommand{\ResUnseenRtcNudge}{67.7} %
\newcommand{\ResUnseenRtcNudgeJerk}{0.176} %
\newcommand{\ResUnseenRtcNudgePlus}{76.7} %
\newcommand{\ResUnseenRtcNudgePlusJerk}{0.229} %
\newcommand{\ResAlohaNaiveDmin}{70.0} %
\newcommand{\ResAlohaNudgeDmin}{80.0} %
\newcommand{\ResAlohaNudgePlusDmin}{73.3} %
\newcommand{\ResAlohaNudgePlusDminPick}{76.7} %
\newcommand{\ResAlohaNaiveDtf}{53.3} %
\newcommand{\ResAlohaNudgeDtf}{70.0} %
\newcommand{\ResAlohaNudgePlusDtf}{76.7} %
\newcommand{\ResAlohaGainDmin}{10.0} %
\newcommand{\ResAlohaGainDtf}{16.7} %
\newcommand{\ResAlohaNudgeAngleDmin}{0.096} %
\newcommand{\ResAlohaPlusAngleDmin}{0.208} %
\newcommand{\ResAlohaPlusMsDmin}{3.66} %
\newcommand{\ResAlohaLatLoDmin}{0.296} %
\newcommand{\ResAlohaLatHiDmin}{0.378} %
\newcommand{\ResAlohaNudgeAngleDtf}{0.187} %
\newcommand{\ResAlohaPlusAngleDtf}{0.295} %
\newcommand{\ResAlohaPlusMsDtf}{4.07} %
\newcommand{\ResAlohaLatLoDtf}{0.906} %
\newcommand{\ResAlohaLatHiDtf}{1.192} %
\newcommand{\ResAlohaAngleCut}{48.5} %
\newcommand{\ResAlohaMsCutLo}{60.2} %
\newcommand{\ResAlohaMsCutHi}{61.9} %
\newcommand{\ResAlohaDelayLo}{6} %
\newcommand{\ResAlohaDelayHi}{14} %
\newcommand{\ResAlohaConvDmin}{100} %
\newcommand{\ResAlohaConvDtf}{95.5} %
\newcommand{\ResAlohaDelaySeconds}{0.83} %
\newcommand{\ResCpuNudgeOneMed}{0.281} %
\newcommand{\ResCpuNudgeOnePNF}{0.381} %
\newcommand{\ResCpuNudgeOnePNN}{0.414} %
\newcommand{\ResCpuNudgeFourMed}{0.230} %
\newcommand{\ResCpuNudgeFourPNF}{0.249} %
\newcommand{\ResCpuNudgeFourPNN}{0.325} %
\newcommand{\ResCpuAtwocOneMed}{30.257} %
\newcommand{\ResCpuAtwocOnePNF}{32.023} %
\newcommand{\ResCpuAtwocOnePNN}{32.550} %
\newcommand{\ResCpuAtwocFourMed}{10.487} %
\newcommand{\ResCpuAtwocFourPNF}{12.724} %
\newcommand{\ResCpuAtwocFourPNN}{12.859} %
\newcommand{\ResCpuShareNudge}{0.6} %
\newcommand{\ResCpuShareAtwoc}{60.5} %
\newcommand{\ResCpuControllerMs}{0.390} %
\newcommand{\ResCpuResizeMs}{0.040} %
\newcommand{\ResCpuTotalMs}{0.430} %
\newcommand{\ResAtwocParamsM}{21.58M} %
\newcommand{\ResAtwocMb}{86.3} %
\newcommand{\ResHeadMb}{2.25} %
\newcommand{\ResHeadParamsExact}{560,143} %
\newcommand{\ResCompFullHighN}{660} %
\newcommand{\ResCompFullHigh}{82.50} %
\newcommand{\ResCompFullAll}{90.45} %
\newcommand{\ResCompFullGoalAll}{92.8} %
\newcommand{\ResCompNoStructHighN}{640} %
\newcommand{\ResCompNoStructHigh}{80.00} %
\newcommand{\ResCompNoStructAll}{87.05} %
\newcommand{\ResCompNoStructGoalAll}{94.0} %
\newcommand{\ResCompLossOnlyHighN}{570} %
\newcommand{\ResCompLossOnlyHigh}{71.25} %
\newcommand{\ResCompLossOnlyAll}{83.05} %
\newcommand{\ResCompLossOnlyGap}{11.25} %
\newcommand{\ResCompNoStructGap}{2.50} %
\newcommand{\ResDevRollOff}{59.0} %
\newcommand{\ResDevRollOffCorr}{0.313} %
\newcommand{\ResDevRollOffJerk}{0.400} %
\newcommand{\ResDevRollOn}{74.0} %
\newcommand{\ResDevRollOnCorr}{0.170} %
\newcommand{\ResDevRollOnJerk}{0.284} %
\newcommand{\ResDevDemoOff}{60.5} %
\newcommand{\ResDevDemoOffCorr}{0.098} %
\newcommand{\ResDevDemoOn}{63.5} %
\newcommand{\ResDevDemoOnCorr}{0.039} %
\newcommand{\ResDiffNudgeAtwocLo}{-2.9} %
\newcommand{\ResDiffNudgeAtwocHi}{3.5} %
\newcommand{\ResCompNoStructHighJerk}{1.321} %
\newcommand{\ResCompLossOnlyHighJerk}{0.307} %
\newcommand{\ResPCompNoStruct}{0.12} %
\newcommand{\ResPCompLossOnly}{0.001} %
\newcommand{\ResPEpNudgeNaive}{0.040} %
\newcommand{\ResPEpNudgePlusNaive}{0.0043} %
\newcommand{\ResPEpRtcNudge}{0.015} %
\newcommand{\ResPEpRtcNudgePlus}{0.29} %
\newcommand{\ResPEpRtcNaive}{0.001} %
\newcommand{\ResPTaskNudgeNaive}{0.099} %
\newcommand{\ResPTaskNudgePlusNaive}{0.081} %
\newcommand{\ResPUnseenNudgePlusNaive}{0.001} %
\newcommand{\ResPUnseenRtcNudgePlus}{0.19} %

\newcommand{\ArxivVersion}{}

\makeatletter
\let\nudge@makecaption\@makecaption
\def\nudge@tabletype{table}
\long\def\@makecaption#1#2{%
  \ifx\@captype\nudge@tabletype
    \vskip\abovecaptionskip
    \parbox[t]{\hsize}{\footnotesize #2}%
  \else
    \nudge@makecaption{#1}{#2}%
  \fi
}
\makeatother

\title{\LARGE\bf
NUDGE: Efficient Structured Action Correction for Vision-Language-Action Models under Latency}
\author{Youngjin Hong, Tian Xie, Mingen Li, Hantao Ye, Ross Worobel, Houjian Yu, Yang Zhao, Changhyun Choi\\
\thanks{This work was supported by the U.S. National Science Foundation (NSF) Award 2143730 and National Research Foundation of Korea (NRF) grant funded by the Korea government (MSIT) (No. RS-2024-00462874). %
Youngjin Hong, Tian Xie, Mingen Li, Hantao Ye, Houjian Yu, Yang Zhao, and Changhyun Choi are with the Department of Electrical and Computer Engineering, Univ. of Minnesota, Minneapolis, USA.
Ross Worobel is with the Department of Computer Science and Engineering, Univ. of Minnesota, Minneapolis, USA
{\tt\small \{hong0745, xie00529, li002852, ye000310, worob006, yu000487, yangzhao, cchoi\}@umn.edu}}}

\begin{document}
\maketitle
\thispagestyle{plain}
\pagestyle{plain}

\begin{abstract}
Vision-language-action models bring about inference delays that can leave commands based on earlier observations, which leads to a temporal mismatch with the current robot state.
We present NUDGE, an efficient per-step action corrector that adjusts delayed VLA commands using current robot state, visual feedback, and recent action history, without any language or VLA hidden features.
Rather than predicting an arbitrary action offset, it learns a bounded transform around the VLA's nominal action.
We also regularize deviation from the nominal action to prevent action correction from competing with the nominal action.
NUDGE constructs correction pairs from recorded demonstrations, aligning stale actions from offline inference of the frozen VLA with later recorded observations and expert actions.
Across \NumTasks{} LIBERO tasks, NUDGE achieves success comparable to the evaluated A2C2 corrector at the two largest trained delays, with \ParamRatio{} times fewer parameters and \ResJerkCutAtwoc\% lower action jerk in simulation.
\NUDGEPlus{}, which uses the same architecture but trains on delayed rollouts, raises success at unseen delays on LIBERO Spatial.
On one physical ALOHA2 insertion task with SmolVLA and \AlohaTrials{} trials per condition, NUDGE achieves \ResAlohaNudgeDmin\% success at natural inference latency and \ResAlohaNudgeDtf\% under approximately one-second delays, versus \ResAlohaNaiveDmin\% and \ResAlohaNaiveDtf\% for naive asynchronous execution.
These results support compact, structured correction as an efficient alternative to larger per-step correctors.
For more details, please refer to our project page:~\url{https://hongyoungjin.github.io/nudge_website/}.

\end{abstract}

\section{Introduction}
\label{sec:introduction}

\begin{figure}[!t]
  \centering
  \includegraphics[width=\linewidth]{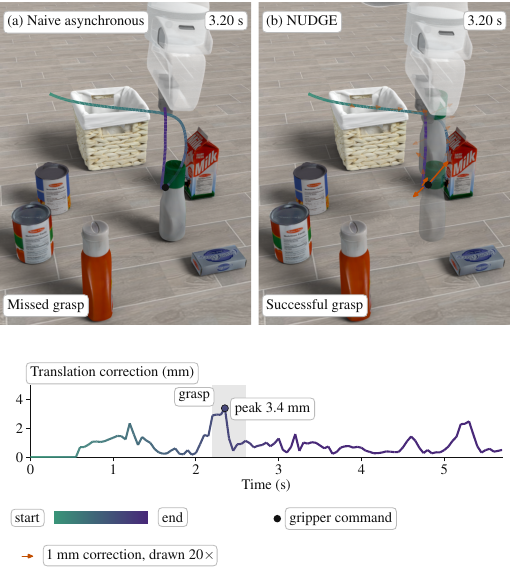}
  \caption{Small corrections, different grasp outcomes.
  Matched LIBERO rollouts share the initial state, base policy, and \FigDelaySec\,s delay.
  Both scenes show the end-effector path up to \FigRampEnd\,s, colored by time, and the dot marks the first gripper command.
  (a) Naive asynchronous execution misses the bottle, while (b) NUDGE grasps it.
  In (b), the faint bottle marks its starting position.
  Arrows show NUDGE's correction magnified \FigArrowMag{} times, drawn at every \FigArrowStride{} step.
  The graph gives the translation correction over the episode, with the grasp window shaded from the first gripper command to closure.
  Its line takes the path color at the same time and keeps the end color after \FigRampEnd\,s, where the path ends.
  Images are rendered by replaying the recorded actions, and the graph shows the change in the commanded translation, not the realized displacement.}
  \label{fig:interfaces}
\end{figure}

Vision-language-action (VLA) models bring broad visual and semantic knowledge into robot control, but their inference often takes longer than the interval between successive robot action commands.
Modern policies therefore predict action chunks: short command sequences produced by a single policy inference~\cite{zhao2023act,chi2023diffusionpolicy,black2024pi0}.
Chunking improves throughput, but does not remove observation-to-execution mismatch.
Observations and robot states evolve while the next chunk is computed, so a selected command may no longer match the current state, as shown in Fig.~\ref{fig:interfaces}.
Network communication latency and limited compute resources can further widen this gap \cite{chen2024fogros2plr,chinchali2019offloading,pohland2026offload}.

Latency-aware methods address this mismatch at different points.
While RTC guides new chunks using committed actions \cite{black2025rtc},
VLASH conditions inference on an estimated future state \cite{tang2025vlash}.
Training-time conditioning methods make chunk generation delay-aware \cite{black2025ttrtc,liao2025dadp}.
A2C2 instead corrects individual actions using incoming observations and features of a base policy \cite{sendai2025a2c2}.
Per-step correction must process feedback within the control interval, making its computational cost particularly important.
This motivates investigating whether compact feedback and a structured action transform can retain correction performance with a smaller model.

We introduce \emph{NUDGE} (\textbf{N}ominal Action \textbf{U}pdates for \textbf{D}elays between \textbf{G}eneration and \textbf{E}xecution),
a compact corrector built around a structured action transform and a minimal-intervention objective.
A stale command may still be useful even when its magnitude or direction needs adjustment.
NUDGE's \HeadParams{}-parameter LIBERO head predicts bounded changes to command magnitude, offset, and planar alignment, starting from the identity transform.
Its inputs include current state, the selected nominal action, local chunk differences, the executed-action history, low-resolution visual features, chunk phase, and delay, while the base VLA remains frozen.

NUDGE constructs correction supervision from recorded demonstrations.
From the observation, the frozen VLA generates action chunks offline. With given delay steps, NUDGE aligns their stale commands with later recorded states and expert actions.
An additional regularization discourages unnecessary deviations from the base action while allowing larger corrections when supported by the supervision signal.

Demonstrations nevertheless omit some states reached under delayed control.
\emph{\NUDGEPlus{}} uses the same architecture and objective, trained instead on delayed-policy rollout states, using the frozen VLA action inferred from the current observation as the target.
We filter heavily drifted rollout segments offline to reduce unreliable supervision.

We evaluate one fixed all-suite head per variant on all \NumTasks{} LIBERO tasks \cite{liu2023libero}.
At the two largest trained delays, NUDGE achieves \ResHighNudge\% success, compared with \ResHighAtwoc\% for A2C2 and \ResHighNaiveInt\% for
naive asynchronous execution, with \ResJerkCutAtwoc\% lower action jerk than A2C2, while \NUDGEPlus{} reaches \ResHighNudgePlus\% success.
RTC, which guides chunk generation instead of correcting individual actions, has the highest pooled success at \ResHighRtc\% and the lowest action jerk at these delays.
The clearest benefit of \NUDGEPlus{} appears at unseen delays on LIBERO Spatial, where it reaches \ResUnseenNudgePlus\% success, compared with \ResUnseenNudge\% for NUDGE, \ResUnseenNaive\% for Naive, \ResUnseenAtwoc\% for A2C2, and \ResUnseenRtc\% for RTC.
On physical ALOHA2, a bimanual robot, a separately trained NUDGE achieves \ResAlohaNudgeDmin\% success with SmolVLA on left-arm banana insertion at natural inference latency and \ResAlohaNudgeDtf\% under approximately one-second delays.
These observed rates exceed naive asynchronous execution by \ResAlohaGainDmin{} and \ResAlohaGainDtf{} percentage points over \AlohaTrials{} trials per condition.

Our contributions are:
\begin{itemize}
  \item A per-step corrector that combines robot state, visual feedback, and executed-action history with a bounded near-identity action transform and nominal-action regularization.
  \item A demonstration-aligned supervision scheme that constructs stale-action/current-state training pairs from offline VLA inference and recorded expert trajectories, together with a rollout-supervised variant using the same correction architecture.
  \item An evaluation across four LIBERO suites, unseen and variable delays, regularization ablations, and RTC composition, extended to physical ALOHA2 with SmolVLA and joint-space actions.
\end{itemize}

\section{Related Work}
\label{sec:related-work}

\paragraph{Chunked Robot Policies and VLAs}
Action chunking amortizes policy inference and represents temporally coherent motion in imitation learning \cite{zhao2023act}.
Generalist robot policies and VLAs extend this interface with language-conditioned visual reasoning \cite{kim2024openvla,intelligence2025pi05visionlanguageactionmodelopenworld}.
Work on efficient VLAs reduces the cost of the base policy through smaller
models \cite{shukor2025smolvla}, continuous action heads \cite{kim2025openvlaoft}, tokenization \cite{pertsch2025fast}, pruning \cite{li2025spvla}, caching, or speculative decoding \cite{wang2025specvla}.
NUDGE complements model acceleration by correcting selected commands while the base policy generates new chunks.

\paragraph{Latency-aware Chunk Execution}
Observation-to-execution mismatch can cause state drift and discontinuities at chunk boundaries.
RTC uses previously committed actions to guide flow sampling and avoid discontinuous replanning \cite{black2025rtc}.
Its training-time extension conditions the policy on executed prefixes \cite{black2025ttrtc}.
VLASH uses future-state estimates for asynchronous inference \cite{tang2025vlash}, while other systems use continuous inferencing \cite{xie2026dynamicvla}, spline representations \cite{yang2026abpolicy}, or explicit delay augmentation \cite{liao2025dadp}.
These methods modify chunk generation, while NUDGE corrects selected commands using current robot feedback and executed-action history.

A2C2 is the closest per-step correction method and uses visual and base-policy features \cite{sendai2025a2c2}.
NUDGE combines compact motion context with a structured action transform to correct actions using a smaller model.
A controlled comparison with SmolVLA on LIBERO reports A2C2 ahead of RTC \cite{agouzoul2026asyncvla}, whereas RTC is ahead of A2C2 with PI0.5 here, so the order may depend on the base policy and the delay schedule.

\paragraph{Residual Learning and Corrective Supervision}
Residual learning augments an existing controller or policy with local action corrections rather than replacing its nominal behavior entirely \cite{silver2018rpl}.
Prior approaches have applied this principle to conventional feedback controllers \cite{johannink2019residual}, demonstration-derived motion primitives \cite{davchev2022residual}, and learned visuomotor policies \cite{alakuijala2021residual}.
NUDGE uses a bounded near-identity action transform and learns from action supervision with nominal-action deviation regularization to preserve useful nominal behavior.

A complementary line of work improves corrective supervision under distribution shift.
DAgger and related intervention-based methods collect expert corrections on learner-visited states \cite{ross2011dagger,kelly2019hgdagger}, while DART perturbs demonstrations to expose the policy to recovery-relevant states \cite{laskey2017dart}.
NUDGE instead constructs temporally aligned stale-action/current-state pairs entirely from recorded demonstrations and offline VLA inference.
\NUDGEPlus{} extends this supervision to delayed-policy rollout states using VLA actions inferred from the current observation as targets, with heavily drifted rollout segments filtered offline.

\section{Method}
\label{sec:method}

\begin{figure*}[!t]
  \centering
  \includegraphics[width=\textwidth]{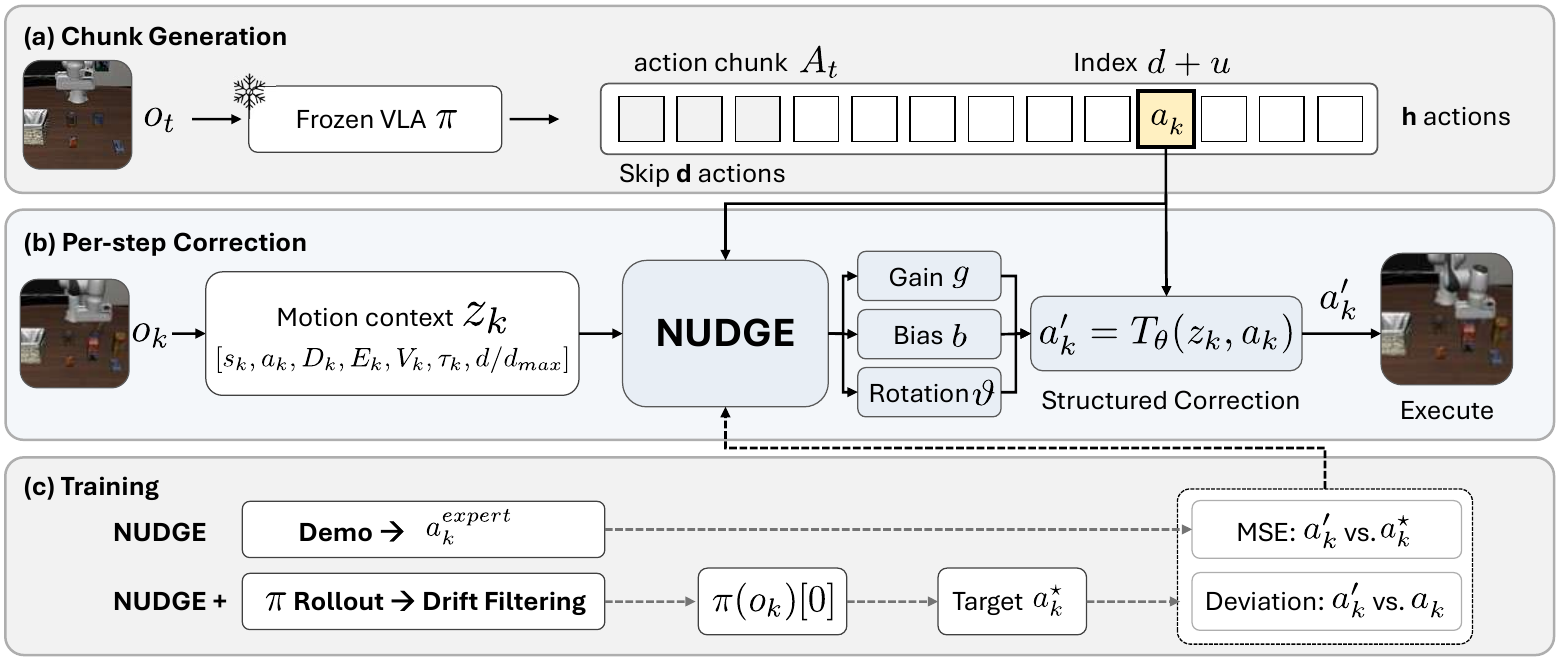}
  \caption{NUDGE pipeline.
  (a) Select the nominal action $a_k$ from the delayed VLA chunk at index $d+u$.
  (b) NUDGE uses motion context $z_k$ to predict bounded gains, biases, and a planar rotation that transform $a_k$ into the executed action $a'_k$.
  (c) NUDGE learns from recorded expert actions.
  \NUDGEPlus{} uses current-observation VLA targets from filtered delayed rollouts.
  Both use MSE and nominal-action deviation losses.
  Dashed arrows indicate training.}
  \label{fig:method-overview}
\end{figure*}

\subsection{Problem Statement}
\label{subsec:delayed-execution}

We consider a robot controlled in discrete time steps, with $m$-dimensional action commands.
Let $\BasePolicy$ denote the frozen base VLA policy and $\ObsAt{t}$ its input observation at inference step $t$, including images, robot state, and the task instruction.
The policy predicts an action chunk $\ChunkAt{t}$ of length $h$, the \emph{prediction horizon}:
\begin{equation}
  \ChunkAt{t}=\BasePolicy(\ObsAt{t}).
  \label{eq:base-chunk}
\end{equation}
We write $\BaseChunkAction{t}{j}$ for its action at index $j\in\{0,\ldots,h-1\}$.
The \emph{execution horizon} $e$ is the nominal number of commands executed from a chunk before switching to the next.
If the next chunk is still being computed, execution may continue beyond $e$ while commands remain available.
The \emph{delay} $d$ is the number of control steps between acquiring the observation for an inference and starting execution of the resulting chunk, including computation and any scheduling wait.

During asynchronous inference, the robot continues executing the previous chunk. 
When execution switches to $\ChunkAt{t}$, its first $d$ actions correspond to elapsed steps and are skipped.
Let $u\geq0$ count the commands already executed from the current chunk.
At step $k=t+d+u$, the selected \emph{nominal action} is
\begin{equation}
  \BaseActionAt{k}=\BaseChunkAction{t}{d+u},\qquad d+u<h.
  \label{eq:selected-action}
\end{equation}
The nominal segment satisfies $d+e\leq h$.
Although action indices align with execution time, changes between the inference observation $\ObsAt{t}$ and current observation $\ObsAt{k}$ can leave the nominal command mismatched to the current state.

Per-step residual correction expresses the executed command $\AppliedActionAt{k}$ as
\cite{sendai2025a2c2}
\begin{equation}
  \AppliedActionAt{k}=\BaseActionAt{k}+\ActionCorrectionAt{k},
  \label{eq:residual-correction}
\end{equation}
where $\ActionCorrectionAt{k}$ adjusts the selected base action using current
feedback.
Our objective is to correct this mismatch at the control rate
while preserving useful nominal motion and keeping the base VLA frozen.

\subsection{NUDGE with Motion Context}

NUDGE obtains the correction through a structured transform $\Transform$ with learned parameters $\theta$.
We call the combination of robot state, visual feedback, action features, and timing information at control step $k$ the \emph{motion context} $\ContextAt{k}$.
The executed action and corresponding residual are
\begin{equation}
  \AppliedActionAt{k}=\Transform(\ContextAt{k},\BaseActionAt{k}),\qquad
  \ActionCorrectionAt{k}=\AppliedActionAt{k}-\BaseActionAt{k}.
  \label{eq:nudge-action}
\end{equation}
Fig.~\ref{fig:method-overview} shows per-step correction during VLA inference and the two training schemes: NUDGE learns from demonstrations, while \NUDGEPlus{} learns from delayed rollouts using the same architecture and objective.

For LIBERO, the motion context $\ContextAt{k}\in\mathbb{R}^{\ContextDim}$ combines current feedback with executed-action history and timing:
\begin{equation}
\ContextAt{k}=[\StateAt{k},\BaseActionAt{k},\LocalProfileAt{k},
\EfferenceAt{k},\VisualInputAt{k},\PhaseAt{k},d/d_{\max}],
\label{eq:nudge-context}
\end{equation}
where $\StateAt{k}\in\mathbb{R}^{8}$ is the current proprioceptive state, $\LocalProfileAt{k}\in\mathbb{R}^{70}$ contains five backward and five forward differences around the selected 7-D action, and $\EfferenceAt{k}\in\mathbb{R}^{35}$ contains the five most recently executed actions.
The visual feature $\VisualInputAt{k}\in\mathbb{R}^{\VisualDim}$ concatenates the current $\VisualRes\times\VisualRes$ RGB image and its difference from the preceding frame.
The execution phase $\PhaseAt{k}=u/e$ measures progress relative to the nominal horizon, and $d_{\max}$ is the largest training delay.
The corrector uses neither language nor VLA hidden features.

A three-hidden-layer, width-\HiddenWidth{} SiLU MLP $f_\theta$ with dropout \Dropout{} maps this vector to 15 outputs that parameterize the transform.
Its final layer is initialized to zero, so the initial controller is exactly the identity.

\subsection{Structured Near-Identity Transform}
\label{subsec:transform}

Because a delayed command can retain useful local motion, we use motion context to adjust its magnitude, offset, and planar direction through a bounded transform.
Our transform follows the action-alignment principle of applying learned linear maps and offsets to base-policy commands \cite{zentner2021geometry}, with bounded parameters predicted from the current motion context.

For LIBERO, we use a 7-D end-effector command ($m=7$), $a=[v_x,v_y,v_z,\omega_1,\omega_2,\omega_3,u_g]$, omitting the step index for clarity.
Here $v=(v_x,v_y,v_z)$ is the translation command, and $u_g$ is the gripper opening/closing command.
The rotation command $\omega=(\omega_1,\omega_2,\omega_3)$ uses an axis-angle representation, with components along the world $x$, $y$, and $z$ axes, respectively.
The transform produces the corrected command $a'=[v',\omega',u'_g]$ through bounded gains, biases, and a planar rotation, written as one homogeneous matrix $M$:
\begin{equation}
  \setlength{\arraycolsep}{2.5pt}\renewcommand{\arraystretch}{1.2}
  \begin{bmatrix}v'_{xy}\\ v'_z\\ \omega'\\ u'_g\\ 1\end{bmatrix}
  =
  \begin{bmatrix}
    R_\vartheta G_{xy} & 0 & 0 & 0 & b_{xy}\\
    0 & g_z(v_z) & 0 & 0 & b_z\\
    0 & 0 & G_\omega & 0 & b_\omega\\
    0 & 0 & 0 & 1 & b_g\\
    0 & 0 & 0 & 0 & 1
  \end{bmatrix}
  \begin{bmatrix}v_{xy}\\ v_z\\ \omega\\ u_g\\ 1\end{bmatrix},
  \label{eq:structured-transform}
\end{equation}
where $xy$ denotes the planar components, $R_\vartheta=R(\vartheta)$ a planar rotation, $G_{xy}=\operatorname{diag}(g_{xy})$, and $G_\omega=\operatorname{diag}(g_\omega)$.
The vertical gain $g_z(v_z)$ selects $g_z^-$ for $v_z<0$ and $g_z^+$ otherwise, allowing different scaling of downward and upward commands.
The map is therefore affine on each side of $v_z=0$, so the transform is piecewise affine.
Separating planar rotation from vertical scaling allows approach-direction adjustments while independently scaling upward and downward motion.
The head outputs $r=\tanh f_\theta(\ContextAt{k})\in(-1,1)^{15}$, partitioned as $r=[r_g,r_b,r_\vartheta]$ and setting the 15 free entries of $M$: seven gains, seven biases, and one angle.
Fixed positive scales $s_g,s_b,s_\vartheta$ map these outputs to
\begin{equation}
  g=\exp(s_g\odot r_g),\qquad b=s_b\odot r_b,\qquad
  \vartheta=s_\vartheta r_\vartheta,
  \label{eq:transform-parameters}
\end{equation}
where $g=[g_{xy},g_z^-,g_z^+,g_\omega]$, $b=[b_{xy},b_z,b_\omega,b_g]$, and $\odot$ and exponentiation act elementwise.
Substituting these parameters into $M$ in Eq.~\eqref{eq:structured-transform} yields Eq.~\eqref{eq:nudge-action}.
Thus $r$ parameterizes the transform rather than directly predicting the action residual.
At $r=0$, all gains equal one and all biases and the angle vanish, so $M$ is the identity and the nominal action is recovered.
The complete head has \ResHeadParamsExact{} parameters, and its model state, including normalization buffers, is \ResHeadMb\,MB.

\subsection{NUDGE: Demonstration-Aligned Supervision}
\label{subsec:distillation}

NUDGE reuses recorded demonstrations to pair stale VLA actions with temporally aligned expert actions and motion context.
Let $o_t^{\mathrm{demo}}$ and $a_t^{\mathrm{expert}}$ denote the recorded observation and expert action at demonstration step $t$, respectively.
Run the frozen base policy $\BasePolicy$ offline at frame $t$ and sample delay $d$ and
execution offset $u$.
For $k=t+d+u$, let $a_k^\star$ denote the aligned supervision target and construct the training pair
\begin{equation}
 \BaseActionAt{k}=\BasePolicy(o_t^{\mathrm{demo}})[d+u],\qquad
 a_k^\star=a_k^{\mathrm{expert}}.
 \label{eq:demo-supervision}
\end{equation}
Current state and visual features come from recorded frame $k$, while local action differences come from the chunk inferred at step $t$.
The motion context includes the executed-action history, which holds the five commands most recently sent to the robot.
After the initial chunk, these are corrected commands, which generally differ from both the expert actions and the stale actions of the delayed chunk.
Demonstrations contain no corrected commands, so training builds the history as $\beta$ times the preceding expert actions plus $1-\beta$ times the stale actions.
The weight $\beta$ is drawn uniformly from $[0,1]$ for each inference, which exposes the corrector to histories ranging from fully stale to fully expert.

\subsection{\NUDGEPlus{}: Delayed-Rollout Supervision}
\label{subsec:truncation}

Recorded demonstration states and expert action histories can differ from those encountered under delayed execution, creating covariate shift.
\NUDGEPlus{} extends supervision to delayed-policy trajectories.
We run the frozen VLA with the naive delayed scheduler and run it again on each retained current observation:
\begin{equation}
 a_k^\star=\BasePolicy(\ObsAt{k})[0].
 \label{eq:fresh-teacher}
\end{equation}
The first action predicted from the current observation $\ObsAt{k}$ provides the target.
\NUDGEPlus{} is trained separately using this target and states, stale actions, and executed-action histories from delayed rollouts.
Unlike iterative dataset aggregation \cite{ross2011dagger}, training trajectories are collected with the fixed, uncorrected policy.
This offline VLA inference provides the supervision.

\paragraph*{Drift Filtering}
When delayed execution moves the robot far from states encountered during successful task execution, the VLA's prediction at the current observation may become an unreliable supervision target.
We therefore filter delayed rollouts offline using end-effector positions from successful rollouts of the same task collected at a low delay.
Pool these positions into a set $\mathcal R$ and let $p_k\in\mathbb R^3$ be the end-effector position at rollout step $k$.
We measure its distance to the nearest position in $\mathcal R$:
\begin{equation}
  \delta_k=\min_{p\in\mathcal R}\|p_k-p\|_2.
  \label{eq:drift-distance}
\end{equation}
Matching positions across the entire set allows trajectories to progress at different speeds.

\begin{figure}[t]
  \renewcommand{\NUDGEPlus}{NUDGE\raisebox{0.5ex}{+}}
  \centering
  \includegraphics[width=\columnwidth,trim=0 13bp 0 13bp,clip]{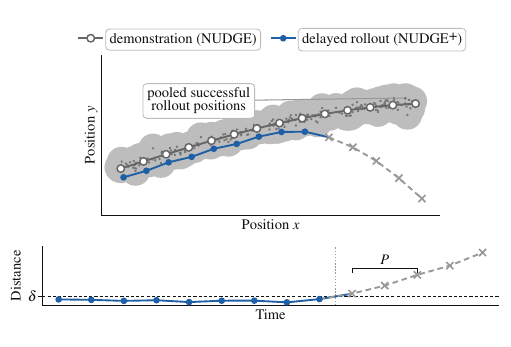}
  \caption{Drift filtering for \NUDGEPlus{}.
  Demonstration states (NUDGE) use expert action targets, and delayed rollout states (\NUDGEPlus{}) use VLA targets at the current observation.
  Top: schematic of end-effector positions in a plane. The gray region lies within the distance threshold of the pooled positions of successful rollouts.
  Bottom: distance of each rollout position to the nearest pooled position, with the distance threshold $\delta$ dotted, and the first run of $P$ consecutive violations, from which samples are cut.}
  \label{fig:drift-filtering}
\end{figure}

A step violates the drift rule when $\delta_k$ exceeds the distance threshold $\delta$, and a rollout is cut only after $P$ consecutive violations, so isolated excursions do not truncate it.
\ifdefined\ArxivVersion
Appendix~\ref{app:drift} gives the threshold values and an additional height rule.
\fi
We retain the samples before the first persistent violation and discard all samples starting from its first step, as illustrated in Fig.~\ref{fig:drift-filtering}.
Samples from the initial action chunk are excluded because that chunk executes without correction.
Samples collected before persistent drift can therefore contribute to training even if the rollout eventually fails.
Filtering determines the offline training data, and deployment applies the learned corrector at each subsequent control step.

\subsection{Minimal-Intervention Objective}

For training sample $i$, let $\BaseActionAt{i}$ be the nominal action, $\AppliedActionAt{i}=\Transform(\ContextAt{i},\BaseActionAt{i})$ the corrected action, and $a_i^\star$ the supervision target.
Let $w_i>0$ be its sample weight and $W$ a positive diagonal matrix of action-dimension weights.
We use a fixed $W$ that emphasizes translational alignment and downweights gripper discrepancies.
The sums below run over the training batch, with division by $m$ averaging over action dimensions.

We use weighted mean-squared error (MSE) between the corrected action and its aligned target:
\begin{equation}
 \mathcal L=
 \frac{\sum_iw_i\|W^{1/2}(\AppliedActionAt{i}-a_i^\star)\|_2^2}
      {m\sum_iw_i}.
 \label{eq:target-fit}
\end{equation}
For NUDGE, the target is the recorded expert command.
For \NUDGEPlus{}, it is the VLA command predicted from the current rollout observation.

The deviation loss $\mathcal L_{\mathrm{dev}}$ regularizes correction magnitude:
\begin{equation}
 \mathcal L_{\mathrm{dev}}=
 \frac{\sum_iw_i\|W^{1/2}(\AppliedActionAt{i}-\BaseActionAt{i})\|_2^2}
      {m\sum_iw_i}.
 \label{eq:energy}
\end{equation}
Together, the two terms favor adjustments that improve target agreement while limiting departures from the base policy.
Using the same $W$ measures target error and correction magnitude consistently.

We also use mean-squared penalties $\Omega_g$, $\Omega_b$, and $\Omega_\vartheta$ on log-gains, biases, and the planar angle, plus $\Omega_r$ on the bounded head output $r$.
The total objective is
\begin{equation}
 \mathcal L_{\mathrm{total}}=\mathcal L+\lambda_1\mathcal L_{\mathrm{dev}}
 +\lambda_2(\Omega_g+\Omega_b+\Omega_\vartheta)+\lambda_3\Omega_r
 \label{eq:objective}
\end{equation}
where $\lambda_1$ balances target agreement against nominal-action preservation, while $\lambda_2$ and $\lambda_3$ regularize transform parameters and head outputs toward their identity values.

\subsection{Training and Deployment Scope}

\NUDGEPlus{} rollouts use $d\in\{4,8,12,16\}$, so $d=0$ is not a trained delay for it.
The comparison of the two models includes differences in data coverage, targets, weighting, and training budget.
\ifdefined\ArxivVersion
Appendix~\ref{app:training} gives the data counts and schedules, and Appendix~\ref{app:current-implementation} gives feature preprocessing and joint-space transform details.
\fi

\section{Experiments}
\label{sec:experiments}

Our experiments address five research questions:
\begin{enumerate}
  \item Can compact correction maintain task success and smooth motion at low computational cost? (Sections~\ref{subsec:trained-delays}--\ref{subsec:resource-cost})
  \item How robust is correction to unseen and changing delays? (Sections~\ref{subsec:unseen-delays} and~\ref{subsec:variable-latency})
  \item Can per-step correction complement RTC without retraining? (Section~\ref{subsec:rtc-composition})
  \item How does nominal-action regularization affect correction? (Section~\ref{subsec:deviation-ablation})
  \item Does the approach remain effective on a physical robot with a different base policy and action representation? (Section~\ref{subsec:real-robot})
\end{enumerate}

\subsection{LIBERO Protocol and Baselines}

We evaluate pre-trained PI0.5~\cite{intelligence2025pi05visionlanguageactionmodelopenworld} on all \NumTasks{} tasks across the four LIBERO suites~\cite{liu2023libero}.
Each method uses \EpsPerCell{} episodes per task and delay, with matched initial-state indices and seeds at $d\in\TrainDelaySet$, totaling \EpsPerMethod{} episodes per method.
For LIBERO at \LiberoHz\,Hz, the evaluated delays span 0--0.8\,s of simulated time.
We use prediction horizon $h=\PredHorizon$ and execution horizon $e=\ExecHorizon$ for $d\leq8$, with $e=d$ otherwise.
We emulate latency using observations recorded $d$ steps earlier.
We report 95\% Wilson confidence intervals (CIs) for success rates~\cite{wilson1927probable}, with bracketed ranges denoting these intervals.
\ifdefined\ArxivVersion
Appendices~\ref{app:execution} and~\ref{app:additional-results} provide measurement details and delay-resolved results.
\fi
Each learned head was trained once, so intervals and tests do not cover variation across training runs.

We compare NUDGE and \NUDGEPlus{} with the following baselines:
\begin{itemize}
  \item \textbf{Naive:} the delayed scheduler without action correction.
  \item \textbf{A2C2}~\cite{sendai2025a2c2}: learned per-step action correction. Our LIBERO version is trained on the same demonstrations as NUDGE and takes robot state, the nominal action and its chunk, the chunk phase, PI0.5 hidden features, and a task identifier, with its separate image encoder disabled.
  \item \textbf{RTC}~\cite{black2025rtc}: chunk generation guided by committed actions aligned with the time at which inference starts. It uses the exponential prefix schedule, maximum guidance weight \RtcGuidance, and execution horizon $e(d)$, and needs no training.
\end{itemize}
A2C2, NUDGE, and \NUDGEPlus{} are trained across all \NumTasks{} tasks in the four LIBERO suites.
\ifdefined\ArxivVersion Appendix~\ref{app:training} gives the A2C2 training settings.\fi

\paragraph{NUDGE Settings}
For both LIBERO variants, we use $\lambda_1=\LossEnergy$, $\lambda_2=\LossRegA$, and $\lambda_3=\LossRegB$ in Eq.~\eqref{eq:objective}, with $W=\operatorname{diag}(2,2,2,1,1,1,0.25)$.
We set all gain scales to \GainScale, bias scales to \BiasScaleTrans{} for translation, \BiasScaleRot{} for rotation, and \BiasScaleGrip{} for the gripper, and the angle scale to \AngleScale\,rad.
These preset values are fixed across all LIBERO tasks, suites, and evaluated delays.

\subsection{Success Under Evaluated Delays}
\label{subsec:trained-delays}

\ifdefined\ArxivVersion
\begin{figure*}[t]
  \centering
  \includegraphics[width=\textwidth]{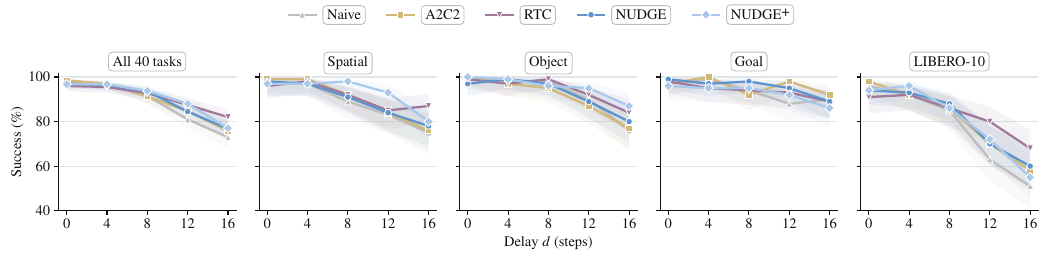}
  \caption{Success under evaluated delays, pooled across \NumTasks{} LIBERO tasks and separated by suite.
  We compare Naive, A2C2, RTC, NUDGE, and \NUDGEPlus{} at matched delays and initial states.
  Each method has 400 episodes per delay in the pooled panel and 100 per suite and delay.
  Shading denotes Wilson 95\% confidence intervals, and the vertical axis starts at 40\%.
  Each NUDGE variant uses one fixed all-suite model.}
  \label{fig:main-results}
\end{figure*}
\fi

\begin{table}[t]
\renewcommand{\NUDGEPlus}{NUDGE\raisebox{0.5ex}{+}}
\centering
{\footnotesize TABLE~\ref{tab:success}\par}
\vspace{3pt}
\begingroup\TableScriptSizes
\footnotesize
\setlength{\tabcolsep}{1.5pt}
\begin{tabular}{lrrrrr}
\toprule
Suite / metric & Naive & A2C2 & RTC & NUDGE & \NUDGEPlus{}\\
\midrule
Spatial $\uparrow$ &79.0&80.0&\underline{86.0}&\cellcolor{tintc}81.0&\cellcolor{tintc}\textbf{86.5}\\
Object $\uparrow$ &83.0&82.0&\underline{88.0}&\cellcolor{tintc}84.5&\cellcolor{tintc}\textbf{91.0}\\
Goal $\uparrow$ &89.0&\textbf{95.0}&91.0&\cellcolor{tintc}\underline{92.0}&\cellcolor{tintc}89.0\\
LIBERO-10 $\uparrow$ &57.0&64.0&\textbf{74.0}&\cellcolor{tintc}\underline{65.0}&\cellcolor{tintc}63.5\\
\midrule
Pooled $\uparrow$ &77.00&80.25&\textbf{84.75}&\cellcolor{tintc}80.63&\cellcolor{tintc}\underline{82.50}\\
95\% CI &{\footnotesize [74.0,79.8]}&{\footnotesize [77.3,82.9]}&{\footnotesize [82.1,87.1]}&\cellcolor{tintc}{\footnotesize [77.7,83.2]}&\cellcolor{tintc}{\footnotesize [79.7,85.0]}\\
\midrule
Action Jerk $\downarrow$ &0.285&0.271&\textbf{0.189}&\cellcolor{tintc}\underline{0.236}&\cellcolor{tintc}0.266\\
Steps $\downarrow$ &199.3&192.0&\textbf{183.1}&\cellcolor{tintc}190.0&\cellcolor{tintc}\underline{189.7}\\
\bottomrule
\end{tabular}

\caption{High-delay LIBERO results at $d=12,16$: 200 episodes per suite and method, 800 pooled.
Suite and pooled rows report success (\%).
Action jerk and steps summarize all four suites, including failed episodes.
Bold marks the highest success and lowest action jerk/steps, and underline marks the second best.}
\label{tab:success}
\label{tab:motion}
\endgroup
\end{table}

Figure~\ref{fig:main-results} summarizes success across the evaluated delays.
At $d=12,16$, RTC achieves the highest pooled success at \ResHighRtc\%.
NUDGE achieves \ResHighNudge\% success, compared with \ResHighAtwoc\% for A2C2 and \ResHighNaive\% for Naive (Table~\ref{tab:success}).
\NUDGEPlus{} reaches \ResHighNudgePlus\% success, with lower success than NUDGE in Goal and LIBERO-10.

Exact paired McNemar tests over episodes, with Holm correction over six comparisons, favor NUDGE ($p=\ResPEpNudgeNaive$), \NUDGEPlus{} ($p=\ResPEpNudgePlusNaive$), and RTC ($p<\ResPEpRtcNaive$) over Naive.
RTC also exceeds NUDGE ($p=\ResPEpRtcNudge$), while RTC and \NUDGEPlus{} do not differ significantly ($p=\ResPEpRtcNudgePlus$).
With tasks as the unit of analysis, only RTC against Naive stays below 0.05 (\ResPTaskNudgeNaive{} for NUDGE and \ResPTaskNudgePlusNaive{} for \NUDGEPlus{} against Naive).
\ifdefined\ArxivVersion Table~\ref{tab:app-tests} lists all tests.\fi

\subsection{Executed Motion and Episode Length}

We define \emph{action jerk} as the mean $\ell_2$ norm of third finite differences of executed commands:
\begin{equation}
  \Delta^3 a'_k=a'_k-3a'_{k-1}+3a'_{k-2}-a'_{k-3}.
  \label{eq:action-jerk}
\end{equation}
We use all seven command components after policy-output denormalization, omit the constant $\Delta t^{-3}$ factor ($\Delta t=0.05$\,s), and average norms over valid within-episode differences.
This measures command irregularity rather than physical motion.
NUDGE reduces action jerk by \ResJerkCutAtwoc\% relative to
A2C2 and \ResJerkCutNaive\% relative to Naive while maintaining competitive success.
RTC has the lowest action jerk at \ResHighRtcJerk.
\NUDGEPlus{} has higher success but higher action jerk than NUDGE
(Table~\ref{tab:motion}).

Despite the same deviation penalty, NUDGE's mean high-delay correction norm $\|\Delta a_k\|_2$ is \ResHighNudgeCorr, compared with \ResHighNudgePlusCorr{} for \NUDGEPlus{}.

\subsection{Incremental Resource Cost}
\label{subsec:resource-cost}

Each NUDGE variant has \HeadParams{} parameters (\ResHeadMb{} MB model state), compared with \ResAtwocParamsM{} (\ResAtwocMb{} MB) for the evaluated all-suite A2C2 head, using \ParamRatio$\times$ fewer parameters.
With batch-one FP32 inference on a Xeon w5-2455X, the \NUDGEPlus{} head has a median inference time of \ResCpuNudgeOneMed{} ms on one core and \ResCpuNudgeFourMed{} ms on four cores, compared with \ResCpuAtwocOneMed{} ms and \ResCpuAtwocFourMed{} ms for A2C2.
On one core this is \ResCpuShareNudge\% of the 50\,ms LIBERO control interval for \NUDGEPlus{} and \ResCpuShareAtwoc\% for A2C2.
Local correction takes approximately \ResCpuTotalMs{} ms on a shared workstation, combining \ResCpuControllerMs{} ms for the controller and \ResCpuResizeMs{} ms for separately timed visual resizing.

\subsection{Unseen-Delay Extrapolation}
\label{subsec:unseen-delays}

\begin{figure}[t]
  \renewcommand{\NUDGEPlus}{NUDGE\raisebox{0.5ex}{+}}
  \centering
  \includegraphics[width=\linewidth]{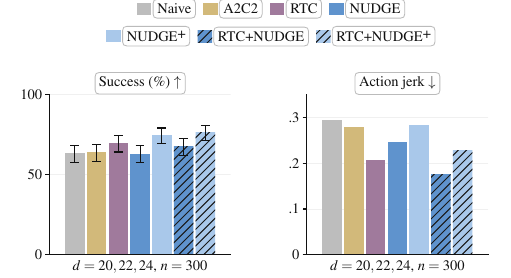}
  \caption{Success with Wilson 95\% whiskers (left) and action jerk (right) at unseen Spatial delays $d=\UnseenDelays$, pooled over \UnseenEps{} episodes per method.
  Bars start at zero.
  Hatched bars are RTC compositions, with neither head retrained.}
  \label{fig:rtc-nudge-composition}
\end{figure}

We evaluate the fixed all-suite models on LIBERO Spatial at $d\in\{20,22,24\}$ (1.0--1.2\,s), using 100 episodes per method and delay with $e=d$.
These delays exceed the training maximum $d_{\max}=\MaxTrainDelay$, which remains the normalization denominator.
NUDGE achieves \ResUnseenNudge\% pooled success, versus \ResUnseenNaive\% for Naive,
\ResUnseenAtwoc\% for A2C2, and \ResUnseenRtc\% for RTC\ifdefined\ArxivVersion{} (Table~\ref{tab:app-extreme})\fi.
NUDGE does not improve observed success over Naive, although its pooled action jerk is lower.

\NUDGEPlus{} reaches \ResUnseenNudgePlus\% pooled success, leading every standalone comparator at every delay.
This is the clearest benefit of \NUDGEPlus{}.
Exact McNemar tests over 300 paired episodes, with Holm correction over six comparisons, show that \NUDGEPlus{} exceeds Naive and NUDGE (both $p<\ResPUnseenNudgePlusNaive$), while its lead over RTC is not significant ($p=\ResPUnseenRtcNudgePlus$).
\ifdefined\ArxivVersion Table~\ref{tab:app-tests} lists all comparisons.\space\fi
Compared with NUDGE, its action jerk is higher, but mean episodes are shorter.

\subsection{Composition with RTC}
\label{subsec:rtc-composition}

NUDGE composes with RTC because they act at different stages: RTC promotes continuity between action chunks, while NUDGE adjusts selected commands using current feedback.
We apply either correction head to RTC's action at index $d+u$, without retraining or retuning either component.
All RTC comparisons align committed actions with the start of inference and use the same 300 paired episodes.

RTC+\NUDGEPlus{} achieves \ResUnseenRtcNudgePlus\% success, versus \ResUnseenRtc\% for RTC and
\ResUnseenNudgePlus\% for \NUDGEPlus{}, the highest observed pooled success (Fig.~\ref{fig:rtc-nudge-composition}).
Compared with RTC alone, adding \NUDGEPlus{} raises action jerk from \ResUnseenRtcJerk{} to \ResUnseenRtcNudgePlusJerk.
Adding NUDGE lowers action jerk to \ResUnseenRtcNudgeJerk{} but does not improve observed success, which is \ResUnseenRtcNudge\%.
Relative to each standalone corrector, adding RTC lowers action jerk for both variants.

\subsection{Variable Inference Latency}
\label{subsec:variable-latency}

We compare Naive, NUDGE, and \NUDGEPlus{} on Spatial with delays that change between inferences, either sampled uniformly from $\{4,8,12,16\}$ or switching in bursts between 4 and 16, with 100 paired episodes per method and profile\ifdefined\ArxivVersion{} (Table~\ref{tab:app-variable})\fi.
\NUDGEPlus{} has the highest observed success in both profiles, and NUDGE has the lowest action jerk.

\ifdefined\ArxivVersion
\subsection{Component Ablations}
\label{subsec:deviation-ablation}

We remove one component of \NUDGEPlus{} at a time and retrain on the same rollouts.
At $d=12,16$, replacing the structured transform with direct action prediction raises action jerk from \ResHighNudgePlusJerk{} to \ResCompNoStructHighJerk{} and lowers success from \ResCompFullHigh\% to \ResCompNoStructHigh\%, a success difference that is not statistically significant ($p=\ResPCompNoStruct$).
This head also lacks the nominal-action skip connection, output bounds, and identity initialization, so the comparison does not isolate the gains and rotation.
Removing the five loss penalties lowers success to \ResCompLossOnlyHigh\% ($p<\ResPCompLossOnly$) and raises action jerk to \ResCompLossOnlyHighJerk.
Both $p$-values come from exact McNemar tests with Holm correction.
Appendix~\ref{app:component-ablation} gives details, and Appendix~\ref{app:deviation-ablation} varies the deviation penalty alone.
\fi

\subsection{Real-Robot Evaluation}
\label{subsec:real-robot}

\begin{figure}[t]
\centering
\includegraphics[width=\columnwidth]{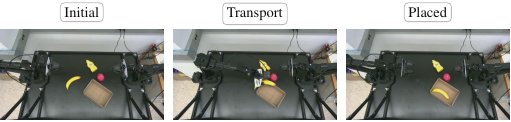}
\caption{ALOHA2 setup, shown with frames from a demonstration: initial scene, banana transport, and placement inside the box.}
\label{fig:aloha-tasks}
\end{figure}

We evaluate SmolVLA~\cite{shukor2025smolvla} on the bimanual ALOHA2 robot~\cite{aloha2team2024aloha2} for left-arm banana insertion (Fig.~\ref{fig:aloha-tasks}), extending the evaluation to another embodiment, policy, and action representation.
The base policy, NUDGE, and A2C2 use 80 successful demonstrations.
\NUDGEPlus{} uses \AlohaPairs{} retained state--action pairs from \AlohaRollouts{} delayed-policy rollouts (\AlohaRolloutsTrain{} training, \AlohaRolloutsVal{} validation), spanning observed delays of 8--10, 18, and 25 steps.

\paragraph{Protocol}
SmolVLA predicts chunks of $h=\PredHorizon$ actions from high/low camera images, language, and joint state.
Each 14-D action contains six joint-position targets and one gripper command per arm.
Arm outputs are offsets from the source observation, converted to absolute joint targets, while gripper targets are already absolute.
Joint-space NUDGE applies gains and biases to intended motion relative to measured joint state, omitting planar rotation.
\ifdefined\ArxivVersion Appendix~\ref{app:joint-transform} gives the scales, bounds, and loss weights.\space\fi
All methods share the base checkpoint, instruction, motor smoothing, and speed settings.
Both schedules use nominal execution horizon $e=\AlohaExec$.
At scheduled delay $d=\AlohaDelay$, inference starts when the current chunk starts, and execution switches after \AlohaExec{} commands.
At natural inference latency $d_{\min}$, inference starts after $e$ commands, and the current chunk continues until the new chunk arrives.
At $d_{\min}$, the realized delay varies by method and chunk from \ResAlohaDelayLo{} to \ResAlohaDelayHi{} control steps.
RTC uses a 25-step commitment estimate in the scheduled regime and estimates delay from recent arrivals at $d_{\min}$.
At the \AlohaHz\,Hz reference rate, $d=\AlohaDelay$ corresponds to \ResAlohaDelaySeconds\,s.
Measured mean wall-clock delays are \ResAlohaLatLoDtf--\ResAlohaLatHiDtf\,s for $d=\AlohaDelay$ and \ResAlohaLatLoDmin--\ResAlohaLatHiDmin\,s for $d_{\min}$ (Table~\ref{tab:aloha-motion}).

Five table-plane positions, $(-9,0)$, $(0,0)$, $(9,0)$, $(0,-8)$, and $(0,8)$\,cm relative to a marked center, are crossed with yaw angles $+30^\circ$, $0^\circ$, and $-30^\circ$.
We perform two repetitions per placement in each regime (\AlohaTrials{} trials per method and regime, 300 total), resetting objects manually.
Pickup and full insertion success are labeled separately.

\begin{table}[t]
\renewcommand{\NUDGEPlus}{NUDGE\raisebox{0.5ex}{+}}
\centering
{\footnotesize TABLE~\ref{tab:aloha-success}\par}
\vspace{3pt}
\begingroup\TableScriptSizes
\footnotesize
\setlength{\tabcolsep}{1.4pt}
\begin{tabular*}{\columnwidth}{@{\extracolsep{\fill}}lrrrrr@{}}
\toprule
Metric & Naive & RTC & A2C2 & NUDGE & \NUDGEPlus{} \\
\midrule
\multicolumn{6}{l}{$d_{\min}$}\\
Pickup (\%) $\uparrow$ & 70.0 & \underline{76.7} & 70.0 & \cellcolor{tintc}\textbf{80.0} & \cellcolor{tintc}\underline{76.7} \\
Success (\%) $\uparrow$ & 70.0 & \underline{73.3} & 66.7 & \cellcolor{tintc}\textbf{80.0} & \cellcolor{tintc}\underline{73.3} \\
95\% CI & {\footnotesize [52.1,83.3]} & {\footnotesize [55.6,85.8]} & {\footnotesize [48.8,80.8]} & \cellcolor{tintc}{\footnotesize [62.7,90.5]} & \cellcolor{tintc}{\footnotesize [55.6,85.8]} \\
Latency (ms) & 296 {\footnotesize (2)} & 378 {\footnotesize (2)} & 301 {\footnotesize (1)} & \cellcolor{tintc}313 {\footnotesize (1)} & \cellcolor{tintc}312 {\footnotesize (2)} \\
Control (Hz) & 29.1 {\footnotesize (.05)} & 29.0 {\footnotesize (.05)} & 22.8 {\footnotesize (.04)} & \cellcolor{tintc}26.7 {\footnotesize (.03)} & \cellcolor{tintc}26.8 {\footnotesize (.02)} \\
Jerk $\downarrow$ & 6.58 {\footnotesize (.17)} & \textbf{4.45} {\footnotesize (.08)} & 6.22 {\footnotesize (.16)} & \cellcolor{tintc}7.11 {\footnotesize (.25)} & \cellcolor{tintc}\underline{5.84} {\footnotesize (.22)} \\
\midrule
\multicolumn{6}{l}{$d=\AlohaDelay$}\\
Pickup (\%) $\uparrow$ & 53.3 & 60.0 & 60.0 & \cellcolor{tintc}\underline{73.3} & \cellcolor{tintc}\textbf{76.7} \\
Success (\%) $\uparrow$ & 53.3 & 56.7 & 60.0 & \cellcolor{tintc}\underline{70.0} & \cellcolor{tintc}\textbf{76.7} \\
95\% CI & {\footnotesize [36.1,69.8]} & {\footnotesize [39.2,72.6]} & {\footnotesize [42.3,75.4]} & \cellcolor{tintc}{\footnotesize [52.1,83.3]} & \cellcolor{tintc}{\footnotesize [59.1,88.2]} \\
Latency (ms) & 906 {\footnotesize (3)} & 906 {\footnotesize (2)} & 1192 {\footnotesize (4)} & \cellcolor{tintc}1007 {\footnotesize (2)} & \cellcolor{tintc}990 {\footnotesize (2)} \\
Control (Hz) & 28.8 {\footnotesize (.05)} & 28.7 {\footnotesize (.05)} & 22.3 {\footnotesize (.06)} & \cellcolor{tintc}26.0 {\footnotesize (.04)} & \cellcolor{tintc}26.5 {\footnotesize (.02)} \\
Jerk $\downarrow$ & 8.69 {\footnotesize (.32)} & \textbf{4.89} {\footnotesize (.10)} & \underline{7.57} {\footnotesize (.18)} & \cellcolor{tintc}9.84 {\footnotesize (.26)} & \cellcolor{tintc}7.64 {\footnotesize (.28)} \\
\bottomrule
\end{tabular*}

\caption{Physical banana insertion: \AlohaTrials{} trials per method/regime, 95\% success CIs, and mean (standard error) for continuous metrics.
Latency measures observation receipt to chunk start, excluding the initial chunk.
Jerk is left-arm RMS (rad/s$^3$).
Telemetry covers the first 10\,s or earlier termination.
Bold marks the best pickup, success, and jerk, and underline marks the second best.}
\label{tab:aloha-success}
\label{tab:aloha-motion}
\endgroup
\end{table}

\begin{figure}[t]
\centering
\includegraphics[width=\columnwidth]{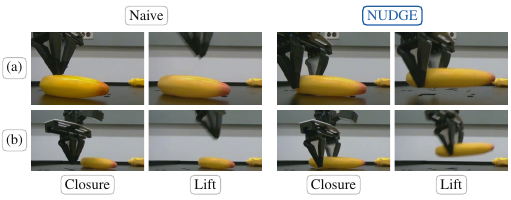}
\caption{Real-robot rollouts at matched nominal banana poses with $d=\AlohaDelay$.
Rows show (a) $(+9,0)$\,cm and (b) $(-9,0)$\,cm, both at $-30^\circ$ yaw.
Naive retracts without the banana, while NUDGE holds it during lift.}
\label{fig:aloha-rollouts}
\end{figure}

\paragraph{Task Success}
NUDGE achieves \ResAlohaNudgeDmin\% success at $d_{\min}$ and \ResAlohaNudgeDtf\% at $d=\AlohaDelay$, exceeding Naive by \ResAlohaGainDmin{} and \ResAlohaGainDtf{} percentage points, respectively.
\NUDGEPlus{} achieves \ResAlohaNudgePlusDmin\% and \ResAlohaNudgePlusDtf\%, respectively.
NUDGE leads in observed success at natural latency, while \NUDGEPlus{} leads at scheduled delay.
\NUDGEPlus{} picks up the banana in \ResAlohaNudgePlusDminPick\% of trials in both regimes, and insertion failures after pickup occur only at $d_{\min}$.
The gains largely arise at pickup (Table~\ref{tab:aloha-success}).
Of NUDGE's pickups, \ResAlohaConvDmin\% lead to insertion at $d_{\min}$, compared with \ResAlohaConvDtf\% at $d=\AlohaDelay$.
Fig.~\ref{fig:aloha-rollouts} illustrates the grasp contrast under scheduled delay.

\begin{figure}[t]
\renewcommand{\NUDGEPlus}{NUDGE\raisebox{0.5ex}{+}}
\centering
\includegraphics[width=\columnwidth,trim=0 5bp 0 0,clip]{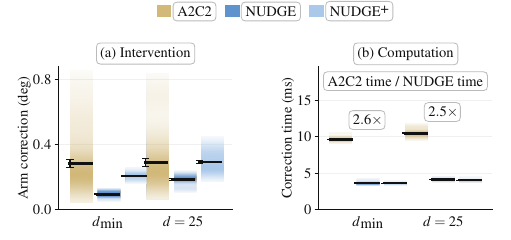}
\caption{Arm correction magnitude (a) and per-step correction time (b) across both delay regimes, drawn as density strips of the \AlohaTrials{} per-trial means with black mean and SEM marks.
The ratio in (b) is the mean A2C2 correction time divided by the mean NUDGE correction time, not policy inference or control-loop speed.
Each strip is a kernel density estimate scaled to its own peak, so darkness is comparable only within a strip, and the tails extend past the observed range.}
\label{fig:aloha-intervention}
\end{figure}

\paragraph{Computation and Intervention}
NUDGE uses smaller arm corrections than A2C2 in both regimes (Fig.~\ref{fig:aloha-intervention}).
With the same head, its mean correction falls from $\ResAlohaNudgeAngleDtf^\circ$ at $d=\AlohaDelay$ to $\ResAlohaNudgeAngleDmin^\circ$ at $d_{\min}$, a \ResAlohaAngleCut\% reduction.
NUDGE's per-step correction time is \ResAlohaMsCutLo--\ResAlohaMsCutHi\% lower than A2C2's across the two regimes, and it maintains a higher achieved control rate (Table~\ref{tab:aloha-motion}).
\NUDGEPlus{} makes larger corrections than NUDGE ($\ResAlohaPlusAngleDmin^\circ$ at $d_{\min}$ and $\ResAlohaPlusAngleDtf^\circ$ at $d=\AlohaDelay$), with similar correction times of \ResAlohaPlusMsDmin{} and \ResAlohaPlusMsDtf\,ms, respectively.
End-to-end delays also depend on policy inference and scheduling, so lower correction overhead does not necessarily imply lower observation-to-chunk-start latency (Table~\ref{tab:aloha-motion}).

\paragraph{Motion}
\ifdefined\ArxivVersion
Physical jerk is defined in Appendix~\ref{app:execution} and differs from the simulation's executed-action metric.
\fi
RTC produces the smoothest measured motion in both regimes.
NUDGE has the highest mean physical jerk in both regimes (Table~\ref{tab:aloha-motion}), so its lower action jerk in simulation does not carry over to measured joint motion on this robot.
\NUDGEPlus{} has lower physical jerk than both NUDGE and Naive.

\section{Conclusion}
\label{sec:conclusion}

NUDGE combines motion context, a near-identity transform, and nominal-action regularization in a compact corrector.
At the two largest trained delays on LIBERO, it reaches success comparable to A2C2 with a much smaller head and lower action jerk, while RTC has the highest pooled success and the lowest action jerk.
At unseen Spatial delays, \NUDGEPlus{} reaches \ResUnseenNudgePlus\% success against \ResUnseenNaive\% for Naive, while NUDGE, trained only on demonstrations, stays at Naive's level.
Adding RTC to \NUDGEPlus{} lowers its action jerk and gives the highest observed success at these delays.
On ALOHA2, NUDGE has the highest observed success at natural latency and \NUDGEPlus{} at scheduled delay, but NUDGE also has the highest measured joint jerk and RTC the lowest.
Future research could couple NUDGE's local correction with action steering or sampling guidance that reshapes upcoming chunks.
Coordinating these two levels under latency could combine longer-horizon adaptation with responsive execution while preserving motion continuity.

\bibliographystyle{ieeetr}
\bibliography{refs}
\clearpage
\appendices
\raggedbottom
\section{Architecture and Training Details}
\label{app:current-implementation}

\subsection{Motion Context}
\label{app:eef-transform-loss}

The proprioceptive state contains end-effector position, axis-angle orientation, and two gripper joint positions.
All action features use the seven-dimensional command representation in Sec.~\ref{subsec:transform}.

For a chunk inferred at step $t$, let $j=d+u$ be its selected index at execution step $k=t+d+u$.
The local action feature concatenates the adjacent differences
\begin{equation}
 D_k=\operatorname{concat}_{\ell=j-5}^{j+4}
 \bigl(A_t[\ell+1]-A_t[\ell]\bigr).
 \label{eq:app-chunk-differences}
\end{equation}
A difference is zero when either of its indices falls outside the predicted chunk.
The executed-action history $E_k$ holds the five preceding executed actions, with missing initial entries padded by zeros.
For NUDGE, each training inference draws one weight $\beta$ uniformly from $[0,1]$ and builds this history as $\beta$ times the preceding expert commands plus $1-\beta$ times the stale commands from the delayed chunk.
This is a training augmentation, and deployment uses the commands actually sent to the robot.

Let $I_k^{16}$ denote the external-camera RGB image resized to $\VisualRes\times\VisualRes$ and scaled to $[0,1]$.
The visual feature is
\begin{equation}
 V_k=\left[\operatorname{vec}(I_k^{16}),\,
 \operatorname{vec}(I_k^{16}-I_{k-1}^{16})\right].
 \label{eq:app-visual-context}
\end{equation}
With no preceding image, the entire visual feature is zero before standardization.
State, nominal action, executed-action history, and visual features are standardized using fixed statistics stored with the checkpoint.
Chunk differences are divided by the action standard deviation without subtracting an action mean.
The timing inputs are $\tau_k=u/e$ and $d/d_{\max}$, with $d_{\max}=\MaxTrainDelay$ for LIBERO, including unseen-delay evaluation.

Input standardization is confined to the features used by the MLP.
The structured transform operates on the original policy-output command $a_k$ after the base policy's output denormalization.
Its output $a'_k$ remains in that same command representation, so no inverse feature standardization is applied after correction.
The simulator subsequently maps these commands to its Cartesian and gripper control inputs.

\subsection{Transform and Objective}

Three hidden layers of width \HiddenWidth{} use SiLU activations and dropout \Dropout.
The output layer predicts seven gain components, seven bias components, and one planar angle, as defined in Eq.~\eqref{eq:transform-parameters}.
The gains comprise two planar gains, separate downward and upward gains, and three rotational gains.
Gripper correction is additive and has no gain in the LIBERO transform.
Zero initialization of the final layer recovers the nominal action exactly.
The head contains \ResHeadParamsExact{} trainable parameters.

The preset bounds and loss weights are given in the NUDGE settings paragraph of Sec.~\ref{sec:experiments}.
Bias bounds are expressed in the policy-output command coordinates.
For reproducibility, the parameter penalties in Eq.~\eqref{eq:objective} average squared values within each parameter group.
The log-gain penalty sums the four group means for planar, downward, upward, and rotational gains.
The bias penalty sums the three group means for translation, rotation, and gripper biases.
The remaining penalties are the mean squared planar angle and mean squared bounded head output $r$.
These parameter penalties are distinct from $\mathcal L_{\mathrm{dev}}$, which penalizes the resulting action change.

\subsection{Optimization and Model Selection}
\label{app:training}

Both LIBERO variants use AdamW with batch size \BatchSize, initial learning rate $\LearnRate$, weight decay $\WeightDecay$, gradient clipping at norm \ClipNorm, and seed \TrainSeed.
A cosine schedule decreases the learning rate toward $\LearnRateFloor$ over the planned \PlannedEpochs-epoch budget.
Validation holds out \ValPercent\% of episodes, keeping samples from each episode within one partition.
The lowest validation objective selects the checkpoint.
Each selected model is fixed across all evaluations.
NUDGE batches whole correction sequences, and \NUDGEPlus{} shuffles individual samples.

NUDGE uses \DemoPairs{} pairs from \DemoEpisodes{} demonstrations with uniform sample weights.
Training ran for \DemoEpochsRun{} of \PlannedEpochs{} planned epochs, and the checkpoint from epoch \DemoBestEpoch{} had the lowest validation loss.
\NUDGEPlus{} uses \RolloutSamples{} retained samples from \RolloutEpisodes{} delayed rollouts and trains for \PlannedEpochs{} epochs.
Its rollouts use delays $d\in\{4,8,12,16\}$, so $d=0$ is not a trained delay for it.
Its sample weights give each LIBERO suite equal total weight, and samples at $d=4$ have half the weight of the other delays.
The main comparison therefore evaluates separately trained methods with different data coverage, targets, weighting, and training budgets.
The component study in Appendix~\ref{app:component-ablation} holds the \NUDGEPlus{} training data fixed.

We trained the A2C2 head on the same demonstrations as NUDGE for \AtwocEpochs{} epochs with batch size \AtwocBatch{} and learning rate $\AtwocLearnRate$.
It takes robot state, PI0.5 hidden features, and a task identifier, and its separate image encoder is disabled.
It is a six-layer transformer head with \ResAtwocParamsM{} parameters.

\subsection{Drift Filtering Settings}
\label{app:drift}

The distance threshold in Sec.~\ref{subsec:truncation} is $\delta=\DriftThresh$\,cm for every task, and the run length is $P=\DriftPersist$.
A rollout is cut at the first run of $P$ consecutive steps beyond $\delta$, or of $P$ consecutive steps more than \DriftHeight\,cm below the lowest reference position.
The reference positions come from successful rollouts at delay $d=\DriftRefDelay$.
Detection begins after \DriftStart{} control steps.

\subsection{Joint-Space Correction on ALOHA2}
\label{app:joint-transform}

ALOHA2 uses a separately trained joint-space head for 14-dimensional absolute targets, with six arm joints and one gripper coordinate per arm.
Let $s_k\in\mathbb R^{14}$ contain the corresponding measured coordinates, and let $g_k,b_k\in\mathbb R^{14}$ be the predicted gains and target biases.
The joint-space transform is
\begin{equation}
 a'_k=s_k+g_k\odot(a_k-s_k)+b_k.
 \label{eq:app-joint-transform}
\end{equation}
Thus the gains scale intended motion relative to the current state rather than absolute joint angles.
The head outputs 28 bounded parameters, with one gain and bias per coordinate, and omits planar rotation.
Arm biases use radians, while gripper biases use the gripper target coordinates.
The log-gain scale is \AlohaLogGain, with bias bounds of \AlohaBiasArm\,rad for arm joints and \AlohaBiasGrip{} for grippers in their native coordinates.
Loss coefficients follow LIBERO, with no planar-angle penalty and action weights of 1 for arm joints and 0.25 for grippers.
The 80 demonstrations are the size of the shared source set.
The SmolVLA base policy uses 72 of them for training and holds out 8, and the NUDGE head uses the same 72 and 8 split of episodes.
The cached policy outputs for A2C2 cover all 80 source episodes.
Inference and control run with an NVIDIA GeForce RTX 2080 Ti GPU.
The two physical execution schedules are specified in Sec.~\ref{subsec:real-robot}.

\section{Evaluation and Measurement Details}
\label{app:execution}

\subsection{Action Timing}

The initial chunk is inferred while the robot is stationary and executes from index zero without correction.
Subsequent chunks use the aligned index $d+u$, and the nominal segment satisfies $d+e\leq h$.
NUDGE applies the predicted correction at every subsequent control step.
The step counts used for LIBERO are defined in the protocol text of Section~\ref{sec:experiments}, and latency and control rate on the robot are given in Table~\ref{tab:aloha-motion}.

\subsection{Success and Continuous Metrics}

Pickup means lifting the banana, while full success additionally requires insertion into the box.
Success rates use 95\% Wilson intervals \cite{wilson1927probable}.
Continuous physical metrics are first summarized within each trial and then reported as the mean and standard error across trials.
For trial summaries $x_1,\ldots,x_n$, the standard error is $s_x/\sqrt n$, where $s_x$ is their sample standard deviation.
All \AlohaTrials{} trials contribute to each mean.

Physical telemetry is restricted to the first 10\,s of each rollout or earlier termination.
Observation-to-execution latency measures observation receipt to the start of the corresponding chunk, excluding the initial chunk.
Arm correction magnitude averages the absolute difference between corrected and nominal targets over 12 arm joints, then over corrected control steps within each trial.
Gripper commands are excluded from this arm-angle metric.
Each trial contributes one mean to Fig.~\ref{fig:aloha-intervention}.

\subsection{Command Irregularity and Physical Motion}

Simulation action jerk uses the third finite difference in Eq.~\eqref{eq:action-jerk}, including all seven executed command components.
Differences are computed within episodes, with no differences across episode boundaries.
The reported mean pools valid differences, and mean episode length includes both successful and failed episodes.
This action-coordinate metric measures changes in commands and does not have physical jerk units.

Physical jerk instead uses timestamped joint velocities from the active left arm.
After removing repeated timestamps, the velocity signal is uniformly resampled and smoothed with a centered 0.2-second boxcar filter.
Two time derivatives give joint jerk, with filter and derivative boundary samples removed.
Let $\dddot q_j(t)$ denote the resulting jerk of left-arm joint $j$, with time measured from the first retained sample and $T_J$ the retained duration.
The trial metric is
\begin{equation}
 J_{\mathrm{phys}}=
 \sqrt{\frac{1}{6T_J}\sum_{j=1}^{6}
       \int_0^{T_J}\dddot q_j(t)^2\,dt},
 \label{eq:app-physical-jerk}
\end{equation}
The integral is evaluated with the trapezoidal rule on the resampled signal.
It is reported in rad/s$^3$ and is not directly comparable to simulation action jerk.

\subsection{CPU Profiling}
\label{app:cpu-profile}

The CPU measurements use an Intel Xeon w5-2455X, PyTorch 2.10.0, FP32 eager inference, and batch size one.
The single-thread run is pinned to one physical core, and the four-thread run to four physical cores.
NUDGE-family profiling uses the \NUDGEPlus{} checkpoint with 200 warmup calls and 2,000 timed calls.
A2C2 uses 20 warmup calls and 100 timed calls.
Both head measurements begin with prepared inputs and exclude the base VLA.
Table~\ref{tab:app-cpu} reports medians and tail latencies on the shared workstation.

\begin{table}[t]
\renewcommand{\NUDGEPlus}{NUDGE\raisebox{0.5ex}{+}}
\centering
{\footnotesize TABLE~\ref{tab:app-cpu}\par}
\vspace{3pt}
\begingroup\TableScriptSizes
\small
\setlength{\tabcolsep}{5pt}
\begin{tabular}{lrrr}
\toprule
Head / threads & Median & 95th pct. & 99th pct.\\
\midrule
\cellcolor{tintc}\NUDGEPlus{} / 1 & \cellcolor{tintc}\textbf{\ResCpuNudgeOneMed} & \cellcolor{tintc}\textbf{\ResCpuNudgeOnePNF} & \cellcolor{tintc}\textbf{\ResCpuNudgeOnePNN}\\
A2C2 / 1 & \underline{\ResCpuAtwocOneMed} & \underline{\ResCpuAtwocOnePNF} & \underline{\ResCpuAtwocOnePNN}\\
\midrule
\cellcolor{tintc}\NUDGEPlus{} / 4 & \cellcolor{tintc}\textbf{\ResCpuNudgeFourMed} & \cellcolor{tintc}\textbf{\ResCpuNudgeFourPNF} & \cellcolor{tintc}\textbf{\ResCpuNudgeFourPNN}\\
A2C2 / 4 & \underline{\ResCpuAtwocFourMed} & \underline{\ResCpuAtwocFourPNF} & \underline{\ResCpuAtwocFourPNN}\\
\bottomrule
\end{tabular}
\caption{Prepared-input head inference time in milliseconds on the same CPU. NUDGE and \NUDGEPlus{} have the same architecture.}
\label{tab:app-cpu}
\endgroup
\end{table}

With one thread, the complete local controller takes a median \ResCpuControllerMs\,ms from prepared visual features, chunk, and state.
Separately timed resizing from $256\times256$ RGB to $\VisualRes\times\VisualRes$ takes \ResCpuResizeMs\,ms.
The approximately \ResCpuTotalMs\,ms figure in the main text is the sum of these separately measured medians.

\section{Additional Results}
\label{app:additional-results}

\subsection{Unseen and Variable Delays}

Tables~\ref{tab:app-extreme} and~\ref{tab:app-variable} give the delay-resolved results underlying Sections~\ref{subsec:unseen-delays}--\ref{subsec:variable-latency}.
The unseen-delay comparison includes all standalone methods and both RTC compositions.
Both variable-delay profiles have a nominal mean delay of 10 steps (0.5\,s).
The bursty profile is a two-state Markov chain over delays 4 and 16, with probability 0.2 of entering the high state and 0.8 of staying in it, and its first state is drawn from the stationary distribution.
Each inference uses the execution horizon of its own sampled delay: $e=10$ at $d=4$ and $e=d$ at $d=16$, so the horizon changes with $d$ from one inference to the next.
The sampled delays at corresponding inferences are the same for paired episodes.
Table~\ref{tab:app-delays} gives the success of every method at each evaluated delay.

\paragraph{Statistical Tests}
Episode-level tests are exact McNemar tests on 800 matched episodes per method at $d=12,16$, with Holm correction over the six comparisons among Naive, RTC, NUDGE, and \NUDGEPlus{}.
Task-level tests treat the \NumTasks{} tasks as clusters.
Each is a paired sign-flip permutation test on the per-task success rate difference, with 100,000 random sign assignments and Holm correction over the same six comparisons.
The unseen-delay tests use the same exact McNemar test on 300 matched episodes per method, with Holm correction over six comparisons.
Table~\ref{tab:app-tests} lists all three families.
A2C2 has no paired test, because only its success counts per condition are available.
The task-bootstrap 95\% interval for the success difference between NUDGE and A2C2 is $\ResDiffNudgeAtwocLo$ to $\ResDiffNudgeAtwocHi$ percentage points.

\begin{table}[t]
\renewcommand{\NUDGEPlus}{NUDGE\raisebox{0.5ex}{+}}
\centering
{\footnotesize TABLE~\ref{tab:app-delays}\par}
\vspace{3pt}
\begingroup\TableScriptSizes
\small
\setlength{\tabcolsep}{5pt}
\begin{tabular}{lrrrrr}
\toprule
Method & $d=0$ & $d=4$ & $d=8$ & $d=12$ & $d=16$\\
\midrule
\multicolumn{6}{l}{Spatial (successes of 100)}\\
Naive & 97 & 97 & 89 & 83 & 75\\
A2C2 & \textbf{99} & \textbf{99} & \underline{92} & 84 & 76\\
RTC & 96 & \underline{98} & \underline{92} & \underline{85} & \textbf{87}\\
\cellcolor{tintc}NUDGE & \cellcolor{tintc}\underline{98} & \cellcolor{tintc}97 & \cellcolor{tintc}91 & \cellcolor{tintc}84 & \cellcolor{tintc}78\\
\cellcolor{tintc}\NUDGEPlus{} & \cellcolor{tintc}97 & \cellcolor{tintc}97 & \cellcolor{tintc}\textbf{98} & \cellcolor{tintc}\textbf{93} & \cellcolor{tintc}\underline{80}\\
\midrule
\multicolumn{6}{l}{Object (successes of 100)}\\
Naive & \textbf{100} & \underline{98} & \underline{98} & 90 & 76\\
A2C2 & \textbf{100} & 97 & 95 & 87 & 77\\
RTC & \underline{99} & 97 & \textbf{99} & \underline{92} & \underline{84}\\
\cellcolor{tintc}NUDGE & \cellcolor{tintc}97 & \cellcolor{tintc}\textbf{99} & \cellcolor{tintc}97 & \cellcolor{tintc}89 & \cellcolor{tintc}80\\
\cellcolor{tintc}\NUDGEPlus{} & \cellcolor{tintc}\textbf{100} & \cellcolor{tintc}\textbf{99} & \cellcolor{tintc}96 & \cellcolor{tintc}\textbf{95} & \cellcolor{tintc}\textbf{87}\\
\midrule
\multicolumn{6}{l}{Goal (successes of 100)}\\
Naive & 97 & \underline{99} & 94 & 88 & \underline{90}\\
A2C2 & 97 & \textbf{100} & 92 & \textbf{98} & \textbf{92}\\
RTC & \underline{98} & 95 & 94 & 93 & 89\\
\cellcolor{tintc}NUDGE & \cellcolor{tintc}\textbf{99} & \cellcolor{tintc}97 & \cellcolor{tintc}\textbf{98} & \cellcolor{tintc}\underline{95} & \cellcolor{tintc}89\\
\cellcolor{tintc}\NUDGEPlus{} & \cellcolor{tintc}96 & \cellcolor{tintc}95 & \cellcolor{tintc}\underline{95} & \cellcolor{tintc}92 & \cellcolor{tintc}86\\
\midrule
\multicolumn{6}{l}{LIBERO-10 (successes of 100)}\\
Naive & \underline{96} & 92 & 85 & 63 & 51\\
A2C2 & \textbf{98} & 92 & \underline{86} & 70 & 58\\
RTC & 91 & 92 & \underline{86} & \textbf{80} & \textbf{68}\\
\cellcolor{tintc}NUDGE & \cellcolor{tintc}94 & \cellcolor{tintc}\underline{93} & \cellcolor{tintc}\textbf{88} & \cellcolor{tintc}70 & \cellcolor{tintc}\underline{60}\\
\cellcolor{tintc}\NUDGEPlus{} & \cellcolor{tintc}94 & \cellcolor{tintc}\textbf{96} & \cellcolor{tintc}\underline{86} & \cellcolor{tintc}\underline{72} & \cellcolor{tintc}55\\
\midrule
\multicolumn{6}{l}{Pooled (successes of 400)}\\
Naive & \underline{390} & 386 & 366 & 324 & 292\\
A2C2 & \textbf{394} & \textbf{388} & 365 & 339 & 303\\
RTC & 384 & 382 & 371 & \underline{350} & \textbf{328}\\
\cellcolor{tintc}NUDGE & \cellcolor{tintc}388 & \cellcolor{tintc}386 & \cellcolor{tintc}\underline{374} & \cellcolor{tintc}338 & \cellcolor{tintc}307\\
\cellcolor{tintc}\NUDGEPlus{} & \cellcolor{tintc}387 & \cellcolor{tintc}\underline{387} & \cellcolor{tintc}\textbf{375} & \cellcolor{tintc}\textbf{352} & \cellcolor{tintc}\underline{308}\\
\bottomrule
\end{tabular}
\caption{Successes at each evaluated delay. Suite blocks have 100 episodes per method and delay, and the pooled block has 400.}
\label{tab:app-delays}
\endgroup
\end{table}
\begin{table}[t]
\centering
{\footnotesize TABLE~\ref{tab:app-tests}\par}
\vspace{3pt}
\begingroup\TableScriptSizes
\small
\setlength{\tabcolsep}{3pt}
\begin{tabular}{lrrrr}
\toprule
Comparison & Wins only & $p$ & Holm $p$ & Task $p$\\
\midrule
\multicolumn{5}{l}{\textit{Trained delays $d=12,16$, 800 episodes}}\\
RTC vs Naive & 88/26 & $<$0.001 & $<$0.001 & $<$0.001\\
\NUDGEPlus{} vs Naive & 106/62 & $<$0.001 & 0.0043 & 0.081\\
NUDGE vs RTC & 45/78 & 0.0037 & 0.015 & 0.081\\
NUDGE vs Naive & 79/50 & 0.013 & 0.040 & 0.099\\
\NUDGEPlus{} vs RTC & 59/77 & 0.14 & 0.29 & 0.63\\
\NUDGEPlus{} vs NUDGE & 87/72 & 0.27 & 0.29 & 0.63\\
\midrule
\multicolumn{5}{l}{\textit{Unseen delays $d=20,22,24$, 300 episodes}}\\
RTC vs Naive & 32/13 & 0.0066 & 0.022 & --\\
\NUDGEPlus{} vs Naive & 55/21 & $<$0.001 & $<$0.001 & --\\
NUDGE vs RTC & 14/34 & 0.0055 & 0.022 & --\\
NUDGE vs Naive & 21/22 & 1.00 & 1.00 & --\\
\NUDGEPlus{} vs RTC & 43/28 & 0.096 & 0.19 & --\\
\NUDGEPlus{} vs NUDGE & 59/24 & $<$0.001 & $<$0.001 & --\\
\bottomrule
\end{tabular}
\caption{Paired tests. Wins only gives the number of episodes solved only by the first-named method, then only by the second-named method. $p$ is an exact McNemar test and Holm $p$ applies Holm correction over the six comparisons in each block. Task $p$ is a Holm-corrected paired sign-flip test over the 40 tasks. A2C2 has no paired test.}
\label{tab:app-tests}
\endgroup
\end{table}

\subsection{NUDGE+ Component Ablations}
\label{app:component-ablation}

We compare the fixed all-suite \NUDGEPlus{} model with two separately trained heads that remove either the structured transform or the minimal-intervention regularization.
Both use the same rollout supervision as \NUDGEPlus{}.
The existing NUDGE--\NUDGEPlus{} results assess the supervision regime separately, with differences in data coverage, targets, weighting, and training history as described in Appendix~\ref{app:training}.
They are not a matched-data ablation of delayed-rollout supervision.

\begin{table*}[t]
\renewcommand{\NUDGEPlus}{NUDGE\raisebox{0.5ex}{+}}
\centering
{\footnotesize TABLE~\ref{tab:app-extreme}\par}
\vspace{3pt}
\begingroup\TableScriptSizes
\small
\setlength{\tabcolsep}{5pt}
\begin{tabular}{lrrrrrr}
\toprule
Method & $d=20$ & $d=22$ & $d=24$ & Pooled [95\% CI] & Jerk & Steps\\
\midrule
Naive & 71/100 (71.0\%) & 58/100 (58.0\%) & 61/100 (61.0\%) & 63.3\% {\footnotesize [57.7,68.6]} & 0.295 & 169.2\\
A2C2 & 61/100 (61.0\%) & 68/100 (68.0\%) & 63/100 (63.0\%) & 64.0\% {\footnotesize [58.4,69.2]} & 0.280 & 170.0\\
RTC & 73/100 (73.0\%) & 68/100 (68.0\%) & \underline{68/100 (68.0\%)} & 69.7\% {\footnotesize [64.2,74.6]} & \underline{0.208} & 158.8\\
\cellcolor{tintc}NUDGE & \cellcolor{tintc}69/100 (69.0\%) & \cellcolor{tintc}57/100 (57.0\%) & \cellcolor{tintc}63/100 (63.0\%) & \cellcolor{tintc}63.0\% {\footnotesize [57.4,68.3]} & \cellcolor{tintc}0.246 & \cellcolor{tintc}170.2\\
\cellcolor{tintc}\NUDGEPlus{} & \cellcolor{tintc}\underline{79/100 (79.0\%)} & \cellcolor{tintc}\textbf{75/100 (75.0\%)} & \cellcolor{tintc}\textbf{70/100 (70.0\%)} & \cellcolor{tintc}\underline{74.7\%} {\footnotesize [69.5,79.3]} & \cellcolor{tintc}0.284 & \cellcolor{tintc}\underline{150.4}\\
\cellcolor{tintc}RTC+NUDGE & \cellcolor{tintc}67/100 (67.0\%) & \cellcolor{tintc}68/100 (68.0\%) & \cellcolor{tintc}\underline{68/100 (68.0\%)} & \cellcolor{tintc}67.7\% {\footnotesize [62.2,72.7]} & \cellcolor{tintc}\textbf{0.176} & \cellcolor{tintc}161.8\\
\cellcolor{tintc}RTC+\NUDGEPlus{} & \cellcolor{tintc}\textbf{86/100 (86.0\%)} & \cellcolor{tintc}\underline{74/100 (74.0\%)} & \cellcolor{tintc}\textbf{70/100 (70.0\%)} & \cellcolor{tintc}\textbf{76.7\%} {\footnotesize [71.6,81.1]} & \cellcolor{tintc}0.229 & \cellcolor{tintc}\textbf{147.6}\\
\bottomrule
\end{tabular}
\caption{Unseen Spatial delays: successes/episodes (percentage) at each delay. The last three columns pool all 300 episodes per method. Jerk is action jerk.}
\label{tab:app-extreme}
\endgroup
\end{table*}
\begin{table*}[t]
\renewcommand{\NUDGEPlus}{NUDGE\raisebox{0.5ex}{+}}
\centering
{\footnotesize TABLE~\ref{tab:app-variable}\par}
\vspace{3pt}
\begingroup\TableScriptSizes
\small
\setlength{\tabcolsep}{5pt}
\begin{tabular}{llrrrr}
\toprule
Profile & Method & Success & 95\% CI & Action jerk & Steps\\
\midrule
IID & Naive & \underline{88/100 (88.0\%)} & {\footnotesize [80.2,93.0]} & 0.250 & \underline{124.0}\\
\cellcolor{tintc}IID & \cellcolor{tintc}NUDGE & \cellcolor{tintc}\underline{88/100 (88.0\%)} & \cellcolor{tintc}{\footnotesize [80.2,93.0]} & \cellcolor{tintc}\textbf{0.195} & \cellcolor{tintc}125.7\\
\cellcolor{tintc}IID & \cellcolor{tintc}\NUDGEPlus{} & \cellcolor{tintc}\textbf{92/100 (92.0\%)} & \cellcolor{tintc}{\footnotesize [85.0,95.9]} & \cellcolor{tintc}\underline{0.225} & \cellcolor{tintc}\textbf{116.9}\\
\midrule
Bursty & Naive & \underline{92/100 (92.0\%)} & {\footnotesize [85.0,95.9]} & \underline{0.218} & \underline{118.0}\\
\cellcolor{tintc}Bursty & \cellcolor{tintc}NUDGE & \cellcolor{tintc}91/100 (91.0\%) & \cellcolor{tintc}{\footnotesize [83.8,95.2]} & \cellcolor{tintc}\textbf{0.186} & \cellcolor{tintc}119.7\\
\cellcolor{tintc}Bursty & \cellcolor{tintc}\NUDGEPlus{} & \cellcolor{tintc}\textbf{95/100 (95.0\%)} & \cellcolor{tintc}{\footnotesize [88.8,97.8]} & \cellcolor{tintc}0.224 & \cellcolor{tintc}\textbf{112.9}\\
\bottomrule
\end{tabular}
\caption{Variable inference latency on Spatial, with 100 paired episodes per method and profile. Success is successes/episodes (percentage). Jerk and episode length include failures.}
\label{tab:app-variable}
\endgroup
\end{table*}

\paragraph{Component Definitions}
The \emph{no-structure} head directly predicts $a'_k=\operatorname{MLP}(z_k)$ with seven unrestricted linear outputs.
It retains the motion context and three-layer hidden backbone, but removes the transform decoder, nominal-action skip connection, output bounds, and identity initialization.
Its objective is $\mathcal L+\mathcal L_{\mathrm{dev}}$.
The gain, bias, angle, and head-output penalties are removed with the decoder.
This compares the structured component as a whole, including its initialization and parameter priors, rather than isolating its geometry.
The direct-output head has \DirectParams{} parameters, compared with \ResHeadParamsExact{} for the structured head.

The \emph{target-loss-only} head retains the structured transform, its bounds, and identity initialization, but minimizes $\mathcal L$ alone.
All five regularization coefficients are zero, corresponding to $\lambda_1=\lambda_2=\lambda_3=0$ in Eq.~\eqref{eq:objective}.
AdamW weight decay remains unchanged.
This comparison tests the combined minimal-intervention regularization, not the deviation penalty in isolation.

\paragraph{Training and Evaluation Controls}
Both new heads train for 160 epochs with seed 42, using the same \RolloutSamples{} retained samples, targets, suite weights, feature normalization, and episode split as the fixed \NUDGEPlus{} reference.
The split contains \SplitTrain{} training samples from \SplitTrainEp{} episodes and \SplitVal{} validation samples from \SplitValEp{} episodes.
The retained training samples have delays $d\in\{4,8,12,16\}$, with no $d=0$ samples.
Optimization follows Appendix~\ref{app:training}, using shuffled individual samples rather than sequence batches.
Each head is selected by its own minimum total validation objective, without selection on rollout success.

Evaluation uses frozen PI0.5 on all \NumTasks{} LIBERO tasks at $d\in\TrainDelaySet$, with \EpsPerCell{} episodes per task and delay.
Initial-state indices and seeds are matched across the three models.
The prediction horizon is $h=\PredHorizon$, with $e=\ExecHorizon$ for $d\leq8$ and $e=d$ otherwise.
The initial chunk executes from index zero without correction, and subsequent chunks use index $d+u$ with unit correction gain.
Each new head contributes \EpsPerMethod{} episodes.
The fixed reference uses \EpsPerMethod{} episodes from an earlier run with the same checkpoint, protocol, initial states, and seeds.
The software versions of that run were not fully recorded.
The primary endpoint is pooled success at $d=12,16$, with 800 episodes per model.

\begin{figure}[t]
  \centering
  \includegraphics[width=\columnwidth]{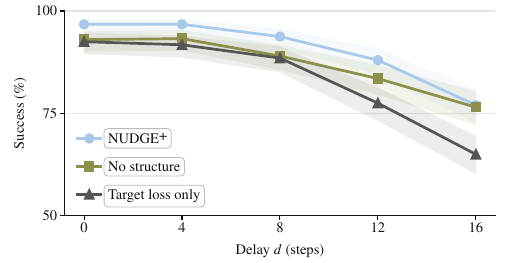}
  \caption{\NUDGEPlus{} component ablations across all \NumTasks{} LIBERO tasks.
  Each model has 400 episodes per delay, with Wilson 95\% confidence intervals, and the vertical axis starts at 50\%.
  No structure uses direct action prediction, and target loss only removes all five regularizers.}
  \label{fig:app-component-ablation}
\end{figure}

\paragraph{Success and Command Irregularity}
At the primary high-delay endpoint, full \NUDGEPlus{} succeeds in \ResCompFullHighN/800 episodes (\ResCompFullHigh\%), compared with \ResCompNoStructHighN/800 (\ResCompNoStructHigh\%) without structure and \ResCompLossOnlyHighN/800 (\ResCompLossOnlyHigh\%) with target loss only.
Table~\ref{tab:app-component-pooled} reports Wilson intervals and motion metrics for this endpoint and the full delay grid.
The target-loss-only head loses \ResCompLossOnlyGap{} percentage points at high delays, supporting the contribution of the combined regularization.
The no-structure difference is \ResCompNoStructGap{} percentage points and is not significant ($p=\ResPCompNoStruct$), while the target-loss-only difference is significant ($p<\ResPCompLossOnly$).
Both values come from exact paired McNemar tests with Holm correction over the two comparisons.

Across all five delays, success is \ResCompFullAll\% for full \NUDGEPlus{}, \ResCompNoStructAll\% without structure, and \ResCompLossOnlyAll\% with target loss only.
Figure~\ref{fig:app-component-ablation} and Table~\ref{tab:app-component-suites} show the delay and suite dependence.
The no-structure head is better on Goal when pooled over delays (\ResCompNoStructGoalAll\% versus \ResCompFullGoalAll\%), while full \NUDGEPlus{} is better on the other three suites.
Both ablated heads produce larger pooled corrections and higher action jerk than the full model at the primary endpoint and across all delays.
These metrics include failed episodes and use the command-space definitions in Appendix~\ref{app:execution}.

\subsection{Deviation-Penalty Ablation}
\label{app:deviation-ablation}

\begin{figure}[t]
  \centering
  \includegraphics[width=\columnwidth]{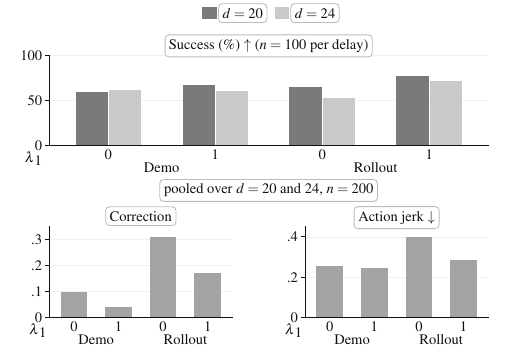}
  \caption{Deviation-penalty ablation on unseen Spatial delays, with the deviation weight at 0 or 1 under demonstration and rollout supervision.
  Success uses \DevEpsPerDelay{} episodes per delay, and correction norm and action jerk are pooled over both delays (\DevEpsPooled{} episodes).
  The heads are trained separately from the main models and evaluated on different seeds.
  Bars start at zero.}
  \label{fig:supervision-energy-ablation}
\end{figure}

These four heads were trained separately from the main models and evaluated on different seeds at $d=20$ and $24$, so their values differ from Table~\ref{tab:app-extreme}.
The demonstration-supervised heads use the all-suite demonstration data, and the rollout-supervised heads use Spatial rollouts.
On unseen Spatial $d=20,24$ with 200 paired episodes per controller, setting the deviation weight to $\lambda_1=1$ raises success under rollout supervision from \ResDevRollOff\% to \ResDevRollOn\%, while the mean correction norm falls from \ResDevRollOffCorr{} to \ResDevRollOnCorr{} and action jerk from \ResDevRollOffJerk{} to \ResDevRollOnJerk{} (Fig.~\ref{fig:supervision-energy-ablation}).
Under demonstration supervision the same change moves success from \ResDevDemoOff\% to \ResDevDemoOn\% and the mean correction norm from \ResDevDemoOffCorr{} to \ResDevDemoOnCorr{}.

\begin{table*}[t]
\renewcommand{\NUDGEPlus}{NUDGE\raisebox{0.5ex}{+}}
\centering
{\footnotesize TABLE~\ref{tab:app-component-pooled}\par}
\vspace{3pt}
\begingroup\TableScriptSizes
\small
\setlength{\tabcolsep}{5pt}
\begin{tabular}{llrrrrr}
\toprule
Delays & Model & Successes/trials & Success (\%) [95\% CI] & Correction & Action jerk & Steps\\
\midrule
\cellcolor{tintc}$d=12,16$ & \cellcolor{tintc}\NUDGEPlus{} & \cellcolor{tintc}660/800 & \cellcolor{tintc}\textbf{82.50} {\footnotesize [79.7,85.0]} & \cellcolor{tintc}0.103 & \cellcolor{tintc}\textbf{0.266} & \cellcolor{tintc}\textbf{189.7}\\
$d=12,16$ & No structure & 640/800 & \underline{80.00} {\footnotesize [77.1,82.6]} & 0.505 & 1.321 & \underline{193.6}\\
$d=12,16$ & Target loss only & 570/800 & 71.25 {\footnotesize [68.0,74.3]} & 0.222 & \underline{0.307} & 213.5\\
\midrule
\cellcolor{tintc}All delays & \cellcolor{tintc}\NUDGEPlus{} & \cellcolor{tintc}1809/2000 & \cellcolor{tintc}\textbf{90.45} {\footnotesize [89.1,91.7]} & \cellcolor{tintc}0.074 & \cellcolor{tintc}\textbf{0.223} & \cellcolor{tintc}\textbf{170.5}\\
All delays & No structure & 1741/2000 & \underline{87.05} {\footnotesize [85.5,88.5]} & 0.328 & 0.838 & \underline{178.1}\\
All delays & Target loss only & 1661/2000 & 83.05 {\footnotesize [81.3,84.6]} & 0.166 & \underline{0.256} & 188.6\\
\bottomrule
\end{tabular}
\caption{Pooled \NUDGEPlus{} component results, with Wilson 95\% intervals. The primary endpoint uses 800 episodes per model at $d=12,16$. All delays uses 2,000 episodes per model at $d=0,4,8,12,16$. Correction is mean $\|\Delta a_k\|_2$, action jerk pools valid command differences, and steps is mean episode length, including failures. Correction is not ranked, because a smaller correction is not better by itself.}
\label{tab:app-component-pooled}
\endgroup
\end{table*}
\begin{table*}[t]
\renewcommand{\NUDGEPlus}{NUDGE\raisebox{0.5ex}{+}}
\centering
{\footnotesize TABLE~\ref{tab:app-component-suites}\par}
\vspace{3pt}
\begingroup\TableScriptSizes
\small
\setlength{\tabcolsep}{5pt}
\begin{tabular}{llrrr}
\toprule
Suite & Delay & \NUDGEPlus{} & No structure & Target loss only\\
\midrule
Spatial & 0 & \cellcolor{tintc}\textbf{97.00} {\footnotesize [91.5,99.0]} & \textbf{97.00} {\footnotesize [91.5,99.0]} & \underline{91.00} {\footnotesize [83.8,95.2]}\\
Spatial & 4 & \cellcolor{tintc}\textbf{97.00} {\footnotesize [91.5,99.0]} & \textbf{97.00} {\footnotesize [91.5,99.0]} & \textbf{97.00} {\footnotesize [91.5,99.0]}\\
Spatial & 8 & \cellcolor{tintc}\textbf{98.00} {\footnotesize [93.0,99.4]} & 87.00 {\footnotesize [79.0,92.2]} & \underline{90.00} {\footnotesize [82.6,94.5]}\\
Spatial & 12 & \cellcolor{tintc}\textbf{93.00} {\footnotesize [86.3,96.6]} & \underline{87.00} {\footnotesize [79.0,92.2]} & 86.00 {\footnotesize [77.9,91.5]}\\
Spatial & 16 & \cellcolor{tintc}\textbf{80.00} {\footnotesize [71.1,86.7]} & \underline{76.00} {\footnotesize [66.8,83.3]} & 75.00 {\footnotesize [65.7,82.5]}\\
Spatial & All & \cellcolor{tintc}\textbf{93.00} {\footnotesize [90.4,94.9]} & \underline{88.80} {\footnotesize [85.7,91.3]} & 87.80 {\footnotesize [84.6,90.4]}\\
\midrule
Object & 0 & \cellcolor{tintc}\textbf{100.00} {\footnotesize [96.3,100.0]} & \underline{95.00} {\footnotesize [88.8,97.8]} & \textbf{100.00} {\footnotesize [96.3,100.0]}\\
Object & 4 & \cellcolor{tintc}\textbf{99.00} {\footnotesize [94.6,99.8]} & \textbf{99.00} {\footnotesize [94.6,99.8]} & \underline{97.00} {\footnotesize [91.5,99.0]}\\
Object & 8 & \cellcolor{tintc}\textbf{96.00} {\footnotesize [90.2,98.4]} & \textbf{96.00} {\footnotesize [90.2,98.4]} & \underline{95.00} {\footnotesize [88.8,97.8]}\\
Object & 12 & \cellcolor{tintc}\textbf{95.00} {\footnotesize [88.8,97.8]} & \underline{93.00} {\footnotesize [86.3,96.6]} & 87.00 {\footnotesize [79.0,92.2]}\\
Object & 16 & \cellcolor{tintc}\underline{87.00} {\footnotesize [79.0,92.2]} & \textbf{88.00} {\footnotesize [80.2,93.0]} & 79.00 {\footnotesize [70.0,85.8]}\\
Object & All & \cellcolor{tintc}\textbf{95.40} {\footnotesize [93.2,96.9]} & \underline{94.20} {\footnotesize [91.8,95.9]} & 91.60 {\footnotesize [88.8,93.7]}\\
\midrule
Goal & 0 & \cellcolor{tintc}\underline{96.00} {\footnotesize [90.2,98.4]} & \textbf{97.00} {\footnotesize [91.5,99.0]} & 91.00 {\footnotesize [83.8,95.2]}\\
Goal & 4 & \cellcolor{tintc}\textbf{95.00} {\footnotesize [88.8,97.8]} & \underline{94.00} {\footnotesize [87.5,97.2]} & 91.00 {\footnotesize [83.8,95.2]}\\
Goal & 8 & \cellcolor{tintc}\underline{95.00} {\footnotesize [88.8,97.8]} & \textbf{96.00} {\footnotesize [90.2,98.4]} & 90.00 {\footnotesize [82.6,94.5]}\\
Goal & 12 & \cellcolor{tintc}\textbf{92.00} {\footnotesize [85.0,95.9]} & \textbf{92.00} {\footnotesize [85.0,95.9]} & \underline{79.00} {\footnotesize [70.0,85.8]}\\
Goal & 16 & \cellcolor{tintc}\underline{86.00} {\footnotesize [77.9,91.5]} & \textbf{91.00} {\footnotesize [83.8,95.2]} & 70.00 {\footnotesize [60.4,78.1]}\\
Goal & All & \cellcolor{tintc}\underline{92.80} {\footnotesize [90.2,94.8]} & \textbf{94.00} {\footnotesize [91.6,95.8]} & 84.20 {\footnotesize [80.7,87.1]}\\
\midrule
LIBERO-10 & 0 & \cellcolor{tintc}\textbf{94.00} {\footnotesize [87.5,97.2]} & 83.00 {\footnotesize [74.5,89.1]} & \underline{88.00} {\footnotesize [80.2,93.0]}\\
LIBERO-10 & 4 & \cellcolor{tintc}\textbf{96.00} {\footnotesize [90.2,98.4]} & \underline{83.00} {\footnotesize [74.5,89.1]} & 82.00 {\footnotesize [73.3,88.3]}\\
LIBERO-10 & 8 & \cellcolor{tintc}\textbf{86.00} {\footnotesize [77.9,91.5]} & 77.00 {\footnotesize [67.8,84.2]} & \underline{79.00} {\footnotesize [70.0,85.8]}\\
LIBERO-10 & 12 & \cellcolor{tintc}\textbf{72.00} {\footnotesize [62.5,79.9]} & \underline{62.00} {\footnotesize [52.2,70.9]} & 58.00 {\footnotesize [48.2,67.2]}\\
LIBERO-10 & 16 & \cellcolor{tintc}\textbf{55.00} {\footnotesize [45.2,64.4]} & \underline{51.00} {\footnotesize [41.3,60.6]} & 36.00 {\footnotesize [27.3,45.8]}\\
LIBERO-10 & All & \cellcolor{tintc}\textbf{80.60} {\footnotesize [76.9,83.8]} & \underline{71.20} {\footnotesize [67.1,75.0]} & 68.60 {\footnotesize [64.4,72.5]}\\
\bottomrule
\end{tabular}
\caption{Suite-resolved component success (\%) with Wilson 95\% intervals. Each delay has 100 matched episodes per model and suite. All pools the five delays, with 500 episodes per model and suite.}
\label{tab:app-component-suites}
\endgroup
\end{table*}

\end{document}